\documentclass[a4paper,review]{cas-sc}

\usepackage[numbers,sort&compress]{natbib}

\usepackage{amsmath}
\usepackage{booktabs}
\usepackage{multirow}
\usepackage{tabularx}
\usepackage{array}
\usepackage{graphicx}
\usepackage{xcolor}
\usepackage{soul}
\usepackage{ragged2e}
\usepackage{algorithm}
\usepackage{algpseudocode}
\usepackage{xurl}
\usepackage{placeins}
\usepackage{caption}

\newcolumntype{Y}{>{\RaggedRight\arraybackslash}X}
\newcolumntype{Z}{>{\Centering\arraybackslash}X}
\newcolumntype{P}[1]{>{\RaggedRight\arraybackslash}p{#1}}

\newcommand{\code}[1]{\texttt{#1}}
\DeclareMathOperator{\clip}{clip}
\DeclareMathOperator{\softmax}{softmax}
\DeclareMathOperator{\searchsorted}{searchsorted}
\begin{document}
\let\WriteBookmarks\relax
\def\floatpagepagefraction{1}
\def\textpagefraction{.001}

\shorttitle{Task/domain-knowledge-guided geometry and scale-guided assignment}
\shortauthors{Lin et~al.}

\title [mode = title]{Task- and Domain-Knowledge-Guided Regression Geometry and Scale-Guided Assignment for Industrial Defect Detection}

%\begin{frontmatter}
                    
\author[1,4,5]{Lin Huang}
\ead{h72001346@163.com}

\author[1]{Yujuan Tan}
\ead{tanyujuan@cqu.edu.cn}
\cormark[1]

\author[2]{Weisheng Li}
\ead{liws@cqupt.edu.cn}

\author[3]{Xiaoshan Yang}
\ead{xiaoshan.yang@nlpr.ia.ac.cn}

\author[4,5]{Suihan Xiao}
\ead{xiaosuihan@inspur.com}

\author[6]{Guangchuan Han}
\ead{18382396240@163.com}

\author[4,5]{Sichao Tang}
\ead{tangsichao21@mails.ucas.ac.cn}

\author[4,5]{Jingfan Hang}
\ead{hangjingfan@inspur.com}

\author[1]{Jing Yu}
\ead{20201401010@cqu.edu.cn}

\author[1]{Yue Niu}
\ead{yuen@cqu.edu.cn}

\affiliation[1]{organization={Chongqing University},%Department and Organization
            addressline={No.55, University Town South Road, Gaoxin District}, 
            city={Chongqing},
            postcode={401331},
            country={China}}

\affiliation[2]{organization={Chongqing University of Posts and Telecommunications},%Department and Organization
            addressline={No.2, Chongwen Road, Nan'an District}, 
            city={Chongqing},
            postcode={400065},
            country={China}}

\affiliation[3]{organization={Institute of Automation, Chinese Academy of Sciences},%Department and Organization
            addressline={95 Zhongguancun East Road, Haidian District}, 
            city={Beijing},
            postcode={100190},
            country={China}}
            
\affiliation[4]{organization={Inspur Yunzhou Industrial Internet Co., Ltd},%Department and Organization
            addressline={No.1036 Langchao Road, Lixia District}, 
            city={Jinan},
            state={Shandong},
            postcode={250101},
            country={China}}

\affiliation[5]{organization={Guoqi Zhimo (Chongqing) Technology Co., Ltd.},%Department and Organization
            addressline={5th Floor, Building B15, Xiantao Data Valley, Yubei District}, 
            city={Chongqing},
            postcode={401122},
            country={China}}

\affiliation[6]{organization={Officers College of PAP},%Department and Organization
            addressline={No. 489, Section 1, Jingxiao Road, Shuangliu District}, 
            city={Chengdu},
            state={Sichuan},
            postcode={610200‌},
            country={China}}

\begin{abstract}
Distributional box regressors commonly use the same unit-spaced integer coordinates at every feature level, irrespective of the geometry of the detection task. We argue that these coordinates can instead encode two related forms of knowledge: \emph{task knowledge}, namely the object-scale and localization structure expressed by detection annotations, and \emph{domain knowledge}, namely the defect-geometry regularities induced by the material, acquisition conditions and annotation protocol of an inspection application. We operationalize both as training-annotation-derived geometric priors, without external rules or a separate knowledge base. Knowledge-guided regression grids (KGRG) use these priors to determine the support and spacing of 16 distance coordinates per feature level, with shared coordinates for soft supervision and expectation decoding. Annealed scale-guided assignment calibration (ASAC) uses the same task structure to weight candidate feature levels during training. On 18,832 synthetic-leather images, the mean paired gains in validation mAP50 over three training seeds were $2.13\%$, $2.33\%$ and $2.40\%$ for YOLOv8s, YOLO11s and YOLO12s, respectively; ASAC alone gained $1.07\%$ on the direct-regression YOLO26s. On COCO, YOLOv8-L scored 0.529 AP with the stock detector and 0.540 with both components. At the same fitted endpoints, nonuniform spacing exceeded uniform spacing by $0.3\%$ AP without ASAC and $0.4\%$ with ASAC. Across five YOLOv8 sizes, the observed AP gains ranged from $0.8\%$ to $1.3\%$. These results support annotation-derived geometric priors as a transferable task-level mechanism, while the leather experiments instantiate them as domain knowledge for a specific inspection setting rather than as validated cross-stage production knowledge.
\end{abstract}

\begin{keywords}
Task knowledge \sep Domain knowledge \sep Distribution-based regression \sep Regression discretization \sep Industrial defect detection \sep Geometric priors
\end{keywords}

\maketitle

\section{Introduction}\label{sec:introduction}\label{loc:E02}

Synthetic-leather inspection provides a concrete setting in which object geometry is both task-relevant and domain-specific. Pin-sized marks, elongated creases and broad surface blemishes must all be localized by the same detector, although a displacement of a few pixels can affect their box overlaps very differently. Existing industrial detectors mainly address this variation through feature fusion, specialized architectures or revised training objectives \cite{surface,iadsurvey,he2020neudet,lv2020gc10det,zhang2024dspyolo}. We investigate a complementary question: can the geometric knowledge already expressed by detection annotations improve localization without changing the detector architecture?

This question concerns the value space of distributional box regression. In detectors trained with Distribution Focal Loss (DFL), each box side is predicted as a distribution over distance coordinates \cite{li2020gfl}, and its expectation gives the decoded distance. The conventional 16-node grid uses fixed endpoints and unit spacing in feature-stride units at every level. The endpoint determines which targets are clipped, while an interior gap determines how far a decoded edge moves when probability mass crosses that gap. Two-node interpolation can represent an in-range target exactly even on a uniform grid; the issue is therefore not representability alone, but whether the coordinate geometry is appropriate for the task's target distribution and probability errors.

We distinguish two sources of geometric knowledge. \emph{Task knowledge} is the scale and localization structure conveyed by bounding-box annotations together with the input resolution and feature strides. It is available in both industrial defect detection and general-object detection. \emph{Domain knowledge} is the inspection-specific manifestation of that structure: for synthetic leather, the annotated defect dimensions reflect the material, acquisition conditions and annotation protocol. In this paper, domain knowledge does not denote an external ontology, expert-authored rules or a separate knowledge base. It denotes empirical geometric regularities whose provenance and applicable domain can be stated and tested.

KGRG operationalizes this knowledge in two mechanisms. First, per-level regression coordinates are fitted to the training-box geometry so that their support and interior spacing reflect the distances the task is expected to represent. Second, ASAC introduces a scale-membership prior into task-aligned assignment, favoring feature levels consistent with an object's annotated scale early in training and annealing this influence thereafter. The first mechanism changes the regression value space; the second changes which candidates supervise it. Both are estimated from training annotations only.

The experiments separate scientific claims that are easily conflated. The leather study tests the domain instantiation on one acquisition setting and image-level split, using three detector families for both components and a fourth for ASAC alone. COCO \cite{mscoco} tests whether the task-level construction transfers beyond the leather domain. Same-support uniform-node controls distinguish endpoint range from interior spacing, while switching ASAC within each grid distinguishes assignment from coordinate effects. The study does not claim that one leather fit encodes all synthetic-leather production stages; that would require stage-specific cohorts and independent material-level validation.

\subsection{Research questions and contributions}

We ask three questions: (i) does annotation-derived coordinate geometry improve localization relative to a fixed unit-spaced value space; (ii) can scale knowledge improve candidate assignment independently of that coordinate change; and (iii) which effects survive matched-support controls and transfer from the leather domain to a general detection task?

The study makes four contributions.
\begin{enumerate}
\item \textbf{Knowledge-guided regression grids.} We replace fixed, unit-spaced DFL coordinates with per-level grids fitted directly from training-box geometry. KGRG determines both the support and interior spacing, uses the same coordinates for adjacent-node soft supervision and expectation decoding, and requires no change to the DFL head width or detector architecture.
\item \textbf{A mechanism-level analysis of coordinate geometry.} We derive a finite-sum decomposition that separates clipping, interpolation and probability-error effects in a decoded side distance. By linking the probability-error term to the per-side training loss, the analysis explains how coordinate spacing can affect localization even when two-node interpolation already represents in-range targets exactly.
\item \textbf{Annealed scale-guided assignment.} We introduce ASAC, which uses annotated object scale to favor appropriate candidate feature levels early in training and anneals this influence to zero. ASAC operates independently of grid fitting and applies to both distributional and direct-regression heads.
\item \textbf{Cross-dataset experimental validation.} Full KGRG improves three-seed mean mAP50 by $2.13\%$, $2.33\%$ and $2.40\%$ on YOLOv8s, YOLO11s and YOLO12s for synthetic leather, while ASAC alone improves YOLO26s by $1.07\%$. Across five YOLOv8 sizes on COCO, the full method improves AP by $0.8\%$--$1.3\%$. Same-support controls further isolate an observed $0.3\%$--$0.4\%$ AP gain from nonuniform spacing, showing that this benefit is not attributable to endpoint selection alone.
\end{enumerate}

% E03
\section{Related work}\label{sec:related}\label{loc:E03}

\subsection{Regression distributions and their coordinates}

FCOS regresses the four distances from a feature location to a box boundary \cite{tian2019fcos}. Generalized Focal Loss represents each distance on discrete coordinates and supervises the two that bracket the target \cite{li2020gfl,li2023gfl}. Subsequent work uses the predicted distribution to estimate localization quality \cite{li2021gflv2} or to transfer information from a teacher detector \cite{zheng2022ld}. KGRG changes the coordinates themselves. Holding the output probabilities fixed while changing their coordinates can move a decoded edge.

D-FINE refines discrete offset distributions across decoder layers using a nonuniform weighting function \cite{peng2025dfine}. UGS combines exponential coordinate spacing with an uncertainty loss and a refinement module \cite{sun2025ugs}. Both are precedents for nonuniform localization. Here the distinctive step is to estimate the support and internal coordinates of nonnegative side distances from box annotations separately at each level, then reuse the existing DFL head.

Classical scalar quantization relates point density to the source distribution under a high-resolution squared-error criterion \cite{panter1951quantization}. Depth estimators illustrate other choices. DORN predetermines thresholds uniformly in log depth \cite{fu2018dorn}, whereas AdaBins and LocalBins adapt their bins to image content \cite{bhat2021adabins,bhat2022localbins}. Our construction fits one grid per feature level for a training set and input size and holds it fixed when decoding new images.

\subsection{Task and domain priors in detection}

Geometric priors enter detectors at several points. Anchor optimization fits reference shapes \cite{zhong2020anchorbox}, while Efficient DETR and Anchor DETR introduce dense priors and query anchors \cite{yao2021efficientdetr,wang2022anchordetr}. These methods illustrate how task structure can be built into reference geometry. KGRG instead treats the DFL coordinates themselves as a task-dependent representation. At the domain level, the same construction captures the geometry of a particular inspection distribution without asserting that the fitted values are universal across materials or stations. TOOD selects training samples using a task-alignment score \cite{feng2021tood}. ASAC modifies that score with a prior over feature levels derived from the annotated object scale. It can be tested with either a stock or a fitted regression grid.

Scale imbalance and label assignment have been addressed through several complementary mechanisms. Libra EBox reshapes positive sampling regions and enhances low-level features for small objects \cite{huang2022scale}. Dynamic label assignment can instead update positive samples from classification and localization predictions \cite{zhang2024dynamicla}, while Gaussian similarity and adaptive anchor mining target the unstable matching of tiny objects \cite{fu2023gaussianla}. These methods modify sampling regions, task heads or anchor-similarity criteria. ASAC specifically adds an annotation-derived scale-membership factor to task-aligned assignment and anneals it during training, leaving the regression grid as a separate control.

\subsection{Mechanistic differences from D-FINE, UGS and TOOD}

\begin{table}[htbp]
\centering
\caption{How closely related methods use geometry or task alignment.}\label{tab:method-differences}
\footnotesize\setlength{\tabcolsep}{3.5pt}
\begin{tabularx}{\linewidth}{@{}P{.14\linewidth}P{.32\linewidth}Y@{}}
\toprule
Method & Where the method acts & Precise difference from KGRG/ASAC \\
\midrule
D-FINE \cite{peng2025dfine} & Nonuniform weighting and iterative distribution refinement across decoder layers & D-FINE refines offset distributions in a DETR decoder. KGRG instead estimates nonnegative per-level DFL coordinates from training-box statistics and reuses a one-stage head, without iterative refinement \\
UGS \cite{sun2025ugs} & Exponential coordinate spacing, uncertainty minimization and perturbation refinement & UGS uses analytical exponential spacing and adds uncertainty/refinement objectives. KGRG estimates the support and lognormal-companded nodes per feature level and introduces neither an uncertainty loss nor a perturbation module \\
TOOD \cite{feng2021tood} & A task-aligned head, sample selection and soft weighting & TOOD uses classification and localization to select and weight samples. ASAC adds a level-dependent scale factor to this criterion. The fitted coordinates affect a separate regression pathway \\
\bottomrule
\end{tabularx}
\end{table}

Supervised inspection benchmarks such as NEU-DET, GC10-DET and DeepPCB provide box annotations \cite{he2020neudet,lv2020gc10det,tang2019deeppcb}. MVTec AD uses a different anomaly-detection protocol \cite{bergmann2019mvtec}. DsP-YOLO, CSDD-Net and twin connected parallel networks improve defect representations through multiscale features, distillation or changes to the training objective \cite{zhang2024dspyolo,zhou2024csddnet,su2024tcpnet}. A re-parameterized feature pyramid for YOLOv8 likewise targets multiscale steel-surface defects through architectural feature fusion \cite{xie2025refpn}. In metal-casting inspection, SFMW-YOLO changes the detection module and preserves fine spatial features during downsampling \cite{liu2025sfmw}. Our leather experiments hold each detector architecture fixed and test what can be gained from the dimensions of the boxes that are already labeled.

\section{Task- and domain-knowledge-guided regression grids}\label{sec:method}

% E04
\subsection{Knowledge sources and testable hypotheses}\label{loc:E04}

The knowledge used here has an explicit task provenance. Given training boxes, an input size and a set of feature strides, the detection task induces a distribution of object scales and nonnegative side distances. KGRG encodes this task knowledge in the coordinates on which DFL probabilities are defined; ASAC encodes it in the relative preference for candidate feature levels. Neither mechanism supplies class semantics or external facts. Their role is to align regression geometry and sample allocation with the localization structure of the task.

Domain knowledge is the application-specific form of these statistics. In synthetic-leather inspection, the annotated scale distribution is shaped by the defect taxonomy, material appearance, imaging geometry and annotation convention. Fitting on leather therefore instantiates domain knowledge for that inspection context. Fitting the same estimator on COCO instead instantiates general-object task knowledge. This distinction makes the claim bounded: cross-dataset experiments test the transfer of the construction, not the universality of any particular fitted grid.

Two hypotheses follow. First, if coordinate geometry is a useful carrier of task knowledge, a companded grid should improve on a uniform grid with the same support; otherwise, any gain can be attributed to endpoint selection alone. Second, if scale membership is useful assignment knowledge, ASAC should have an effect both with stock coordinates and with a direct-regression head. The experimental design includes controls for both hypotheses.

\subsection{From box annotations to per-level coordinates}

A detector has $n_L$ feature levels with strides $s_\ell$. At an assigned anchor, a box produces four scalar edge distances in stride units. For each side, a DFL head outputs $R$ logits $z_k$ on ordered coordinates $C^{(\ell)}=(c_0^{(\ell)},\ldots,c_{R-1}^{(\ell)})$. With $p=\softmax(z)$, one side decodes as
\begin{equation}\label{eq:decode}
\hat d=\sum_{k=0}^{R-1}p_kc_k^{(\ell)},\qquad c_k^{(\ell)}=k\ \text{for stock DFL}.
\end{equation}

\begin{figure}[htbp]
\centering
\includegraphics[width=.96\linewidth,height=.65\textheight,keepaspectratio]{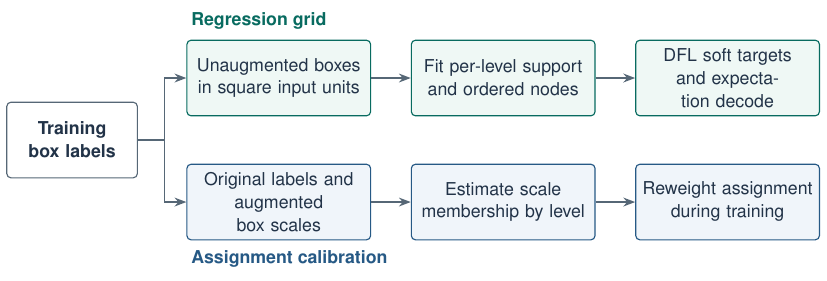}
\caption{From task and domain knowledge to learning mechanisms. The upper branch transforms training-box geometry into per-level regression coordinates; the lower branch transforms annotated object scale into an assignment prior. The same fitted coordinates supervise training and decode predictions. No validation labels, external rules or expert knowledge base enter either branch.}\label{fig:knowledge-chain}
\end{figure}

The three DFL-based leather detectors use $R=16$, including the zero node. Their stock grid spans 0 to 15 stride units. KGRG keeps 16 logits per side. Figure~\ref{fig:knowledge-chain} shows the knowledge pathway: training annotations encode task structure and, for leather, domain-specific defect geometry; these statistics determine regression coordinates and the scale prior for assignment.

For training box $j$, let $(\tilde w_j,\tilde h_j)$ denote width and height normalized by the original image dimensions. Set $w_j=I\tilde w_j$ and $h_j=I\tilde h_j$ for configured input side $I$. These are square-normalized scale proxies. For a nonsquare image, aspect-ratio-preserving resizing generally yields different pixel widths and heights. Let $e_i$ be the empirical quantile at probability $i/n_L$ of the following statistic:
\begin{equation}\label{eq:stratify}
u_j=\tfrac12\log\!\big(\max\{w_jh_j,10^{-9}\}\big),\qquad
\ell_j=\clip\big(\searchsorted(e_{1:n_L-1},u_j),0,n_L-1\big).
\end{equation}

Left insertion assigns a box exactly on an interior boundary to the lower stratum. Ties can therefore give strata different sizes. The construction requires a nonempty proxy sample at each level. Training labels supply the quantiles, fitted distributions and nodes. The number of nodes, support quantile, margin, floor and annealing schedule are fixed design choices. Validation labels do not enter these estimates.

\textbf{Operationalization and leakage control.}
The network learns the logits on coordinates fitted before optimization. Table~\ref{tab:knowledge-provenance} separates knowledge sources from fixed design choices: the former come from training annotations, whereas the latter are methodological hyperparameters rather than learned domain facts. This separation prevents the broad term ``knowledge'' from obscuring what is estimated and what is chosen by the authors.

\begin{table}[htbp]
\centering
\caption{Operationalization of task and domain knowledge. All annotation-derived quantities use training data only; quantiles, margins, node count and annealing settings are fixed design choices rather than additional knowledge sources.}\label{tab:knowledge-provenance}
\footnotesize\setlength{\tabcolsep}{3.5pt}
\begin{tabularx}{\linewidth}{@{}P{.22\linewidth}P{.29\linewidth}P{.23\linewidth}Y@{}}
\toprule
Quantity & Source & Fixed choice or operation & Consequence \\
\midrule
Scale edges $e_i$ and strata & Normalized training-box widths and heights at input size $I$ & Equal-probability boundaries; left insertion & Defines which boxes contribute proxies to each level \\
Proxy sample $\mathcal S_\ell$ & Half-widths and half-heights in stride units & Box-center proxy; repeated values retained & Describes geometry before anchor assignment, not realized target frequencies \\
Support $a_\ell$ & High quantile of $\mathcal S_\ell$ & Quantile 0.999, 5\% margin and floor 3.0 & Sets the clipping range and final node \\
Interior coordinates & Floored lognormal fit to $\mathcal S_\ell$ & Truncated mid-quantiles, ordering safeguards and endpoint rescaling & Allocates a fixed number of nonuniform intervals \\
Cardinality $R=16$ & Detector configuration & Unchanged from the compared DFL heads & Preserves logits per side and learnable head size \\
ASAC membership statistics & Original training labels and a seeded augmented-label sample & Quantile strata, median, spread floor and annealed exponent & Modifies assignment scores during training \\
Validation and test annotations & Excluded from prior estimation & Validation labels score the held-out images & Keeps evaluation labels out of the fitted prior \\
\bottomrule
\end{tabularx}
\end{table}

Grid fitting uses half-side distances from unaugmented labels. ASAC pools normalized object scales from original and augmented labels. Assignment then determines which realized distances reach each fitted grid.

A tied quantile boundary can leave a grid stratum empty. The grid estimator then has no proxy sample for its support quantile. ASAC handles an empty stratum by using the pooled log-scale sample for its median and spread.

\subsection{Support and node spacing}

Pool both half-side lengths of each box in its assigned stratum. The multiset union below retains repeated values, so repeated sizes carry their observed frequency:
\begin{equation}\label{eq:proxy}
\mathcal S_\ell=\biguplus_{j:\ell_j=\ell}
  \left\{\!\left\{\frac{w_j}{2s_\ell},\,\frac{h_j}{2s_\ell}\right\}\!\right\}.
\end{equation}

For an anchor at the box center, the two proxies are the true horizontal and vertical side distances. An off-center anchor sees a shorter distance on one side and a longer one on the other. Task alignment can also select a level outside the box's fitted stratum. Consequently, a high quantile of these proxies does not specify the fraction of actual targets that escape clipping. We choose the per-level endpoint as
\begin{equation}\label{eq:support}
a_\ell=\max\{1.05\,Q_{0.999}(\mathcal S_\ell),3.0\},\qquad
0=c_0^{(\ell)}<\cdots<c_{R-1}^{(\ell)}=a_\ell.
\end{equation}

To allocate the interior coordinates, let $f_V$ denote the fitted density of a positive proxy distance $V$. For a high-resolution scalar quantizer with point density $\rho$ and squared distortion, the leading distortion term is proportional to $\int f_V(v)\rho(v)^{-2}\,dv$. Minimization subject to $\int\rho(v)\,dv=1$ gives $\rho(v)\propto f_V(v)^{1/3}$ \cite{panter1951quantization}. Fit $\log(\max\{v,10^{-9}\})$ by a normal law with sample mean $\mu_\ell^G$ and population-standard-deviation estimate $\sigma_\ell^G$, floored at $10^{-3}$. Writing $x=\log v$ and suppressing the level index gives
\begin{equation}\label{eq:jac}
e^x f_V(e^x)^{1/3}\ \propto\
\exp\!\left(\frac{2x}{3}-\frac{(x-\mu)^2}{6\sigma^2}\right)
\ \propto\ \exp\!\left[-\frac{(x-\mu-2\sigma^2)^2}{6\sigma^2}\right].
\end{equation}

The Jacobian $e^x$ shifts the mean of the log-domain placement law to $\mu_\ell^G+2(\sigma_\ell^G)^2$ and gives variance $3(\sigma_\ell^G)^2$. Let $F_\ell$ denote the CDF of this normal law and $\Phi_{\mathrm{hi},\ell}=F_\ell(\log a_\ell)$. With $K=R-1$ and $\epsilon=10^{-4}$, take the midpoints in cumulative probability on the truncated law and then impose the endpoints:
\begin{equation}\label{eq:compander}
\begin{aligned}
r_k &= \exp\!\left[F_\ell^{-1}\!\left(\frac{k+0.5}{R}\Phi_{\mathrm{hi},\ell}\right)\right],
& b_k &= \max_{j\le k}r_j,\\
\tilde c_k &= b_k+\epsilon k,
& c_k^{(\ell)} &=a_\ell\tilde c_k/\tilde c_K,\qquad c_0^{(\ell)}:=0.
\end{aligned}
\end{equation}

\begin{figure}[htbp]
\centering
\includegraphics[width=1\linewidth,height=.65\textheight,keepaspectratio]{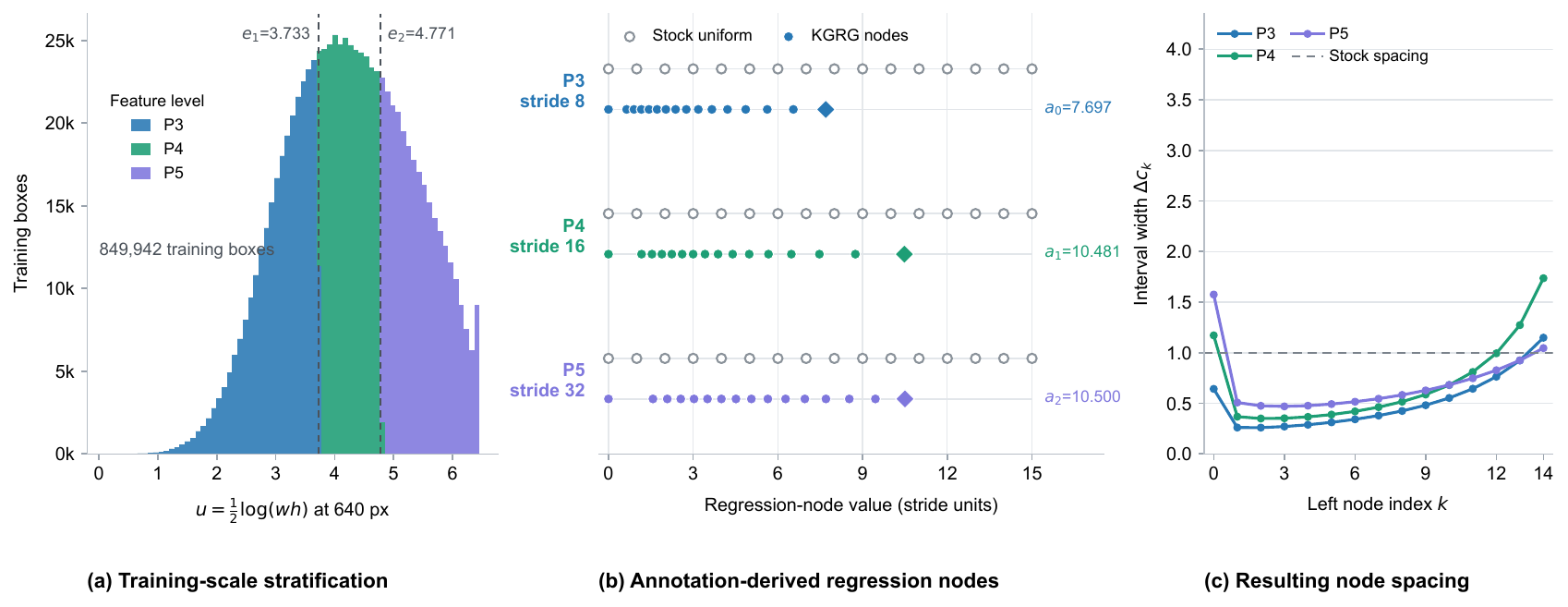}
\caption{Grid reconstructed from COCO train2017 polygon-label envelopes at 640 px. (a) Log-scale proxy and terciles for 849,942 boxes. (b) Stock and fitted coordinates on P3--P5. Diamonds mark the fitted endpoints. (c) Consecutive gaps in stride units. The dashed line marks unit spacing.}\label{fig:coco-train-grid}
\end{figure}

The cumulative maximum and the index perturbation preserve ordering before rescaling. The high-resolution derivation concerns point quantization of the proxy distribution. For the finite grid, the two-node target has the exact in-range expectation derived below. Figure~\ref{fig:coco-train-grid} shows the fitted coordinates and their successive gaps on COCO.

% E05
\subsection{How grid spacing affects a decoded box side}\label{loc:E05}

For a realized side target $y$, first set $y'=\clip(y,0,a_\ell-0.01)$. Apply left insertion to the ordered nodes and clamp the returned index $r$ to $[1,R-1]$. With $l=r-1$ and the level superscript omitted, the implemented weights are
\begin{equation}\label{eq:interpolation}
q_l=\clip\!\left(\frac{c_r-y'}{\max(c_r-c_l,10^{-6})},0,1\right),\quad
q_r=1-q_l,\quad q_k=0\quad(k\notin\{l,r\}).
\end{equation}

For an interval at least as wide as the denominator guard, $q_lc_l+q_rc_r=y'$, including the first interval $[0,c_1]$. The per-edge DFL term is
\begin{equation}\label{eq:dfl-loss}
\mathcal L_{\mathrm{DFL}}(z,y)=-q_l\log p_l-q_r\log p_r,\qquad p=\softmax(z).
\end{equation}

As in the baseline, the loss averages over four sides and weights foreground boxes. To see how a probability error changes a decoded edge, write $\Delta_j=c_{j+1}-c_j$ and $S_j(p)=\sum_{k=j+1}^{R-1}p_k$. Let $e_{\mathrm{int}}=C^\top q-y'$ be the interpolation residual. Expanding each coordinate as a sum of its preceding gaps gives the exact identity
\begin{equation}\label{eq:edge-transfer}
\hat d-y = (y'-y) + e_{\mathrm{int}}
 + \sum_{j=0}^{R-2}\Delta_j\bigl[S_j(p)-S_j(q)\bigr].
\end{equation}

\begin{figure}[htbp]
\centering
\includegraphics[width=.92\linewidth,height=.65\textheight,keepaspectratio]{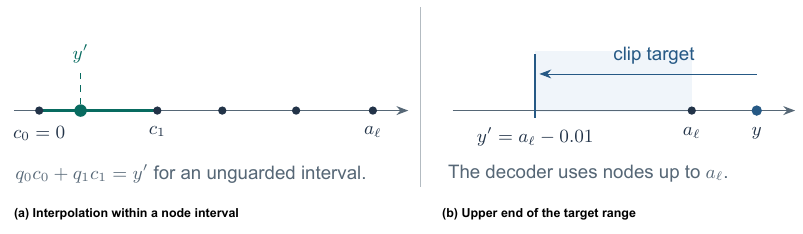}
\caption{Value-space supervision and decoding. A clipped target $y'$ is represented by two neighboring nodes. The first interval can represent interior targets exactly under the interpolation condition in the text. The upper clip starts at $a_\ell-0.01$, while the decoder can approach $a_\ell$. Grid positions are schematic.}\label{fig:value-space}
\end{figure}

Moving probability mass $\eta$ from node $j$ to $j+1$ moves the decoded side by exactly $\eta\Delta_j$. This explains what a smaller gap changes for a given probability error. The residual $e_{\mathrm{int}}$ vanishes whenever $c_r-c_l\geq10^{-6}$. In that case the two-node target has variance $(y'-c_l)(c_r-y')\leq(c_r-c_l)^2/4$, even in the first interval. Targets above $a_\ell-0.01$ still incur clipping (Fig.~\ref{fig:value-space}). Neither calculation determines the probabilities a trained detector will predict.

There is also a support-wide bound. Since $p$ and $q$ have the same total mass, $C^\top(p-q)=(C-a_\ell\mathbf{1}/2)^\top(p-q)$. Each centered coordinate has magnitude at most $a_\ell/2$, hence
\begin{equation}\label{eq:support-bound}
|\hat d-y|\leq |y'-y|+|e_{\mathrm{int}}|
       +\tfrac{1}{2}a_\ell\lVert p-q\rVert_1 .
\end{equation}

The coefficient $a_\ell/2$ is sharp over pairs of distributions on the grid, as moving mass between its two endpoints shows. At fixed support the worst-case coefficient is unchanged by the interior spacing, even though the response to a local error in Eq.~\eqref{eq:edge-transfer} changes.

\textbf{Relation to the training loss.}
For one side, before foreground weighting or averaging, $\nabla_z\mathcal L_{\mathrm{DFL}}=p-q$. Thus the last term of Eq.~\eqref{eq:edge-transfer} is $C^\top\nabla_z\mathcal L_{\mathrm{DFL}}$. Its magnitude also admits a loss bound. With natural logarithms and $H(q)=-\sum_{k:q_k>0}q_k\log q_k$, the excess cross-entropy is $D_{\rm KL}(q\Vert p)=\mathcal L_{\mathrm{DFL}}-H(q)$. Applying Pinsker's inequality \cite[Lemma~2.5]{tsybakov2009} to Eq.~\eqref{eq:support-bound} gives
\begin{equation}\label{eq:loss-bound}|\hat d-y|\le |y'-y|+|e_{\mathrm{int}}|+a_\ell\sqrt{\bigl(\mathcal L_{\mathrm{DFL}}-H(q)\bigr)/2}.\end{equation}

This bound concerns one edge at a specified target and prediction. For an interval of width $\delta<g=10^{-6}$ the denominator guard gives $e_{\mathrm{int}}=(c_r-y')(1-\delta/g)$, so $0\le e_{\mathrm{int}}\le g/4$ in exact arithmetic. On the reconstructed COCO grids the smallest gap is 0.260 stride units, well above the guard. At equal support, changing the internal spacing changes the local transport term but leaves the worst-case coefficient fixed. AP also depends on the joint placement of four edges, class scores and ranking.

% E06
\subsection{Annealed scale-guided assignment calibration}\label{loc:E06}

ASAC pools original training labels with a seeded, unshuffled pass through the augmentation pipeline (up to 100 batches of at most 64 images). It floors each normalized width and height at $10^{-6}$ and partitions their log geometric means into three quantile strata. Within each stratum, $\mu_\ell^A$ is the median and $\sigma_\ell^A$ is the population standard deviation, floored at 0.15. Memberships are used when their number matches the number of feature levels.

For a ground-truth box $g$ on an augmented $H\times W$ input, let $u_g^A=\tfrac12\log(g_wg_h)-\tfrac12\log(HW)$, with each pixel side length floored at $10^{-3}$ before taking logs. For anchor $a$ on level $\ell(a)$ and $A$ anchors in the image, set
\begin{equation}\label{eq:asac}
\begin{aligned}
v_{ga}&=\exp\!\left[-\frac12\left(\frac{u_g^A-\mu_{\ell(a)}^A}{\sigma_{\ell(a)}^A}\right)^2\right],
&\bar v_{ga}&=\frac{v_{ga}}{\max\{A^{-1}\sum_{a'}v_{ga'},10^{-6}\}},\\
M_{ga}&=P_{ga}^{\alpha}\,[\max(0,\mathrm{CIoU}_{ga})]^{\beta}\,\bar v_{ga}^{\gamma_t},
&\gamma_t&=\gamma_0\!\left(1-\frac{t}{\max(T-1,1)}\right).
\end{aligned}
\end{equation}

Here $P_{ga}$ is the predicted probability of the ground-truth class. CIoU is the complete intersection-over-union measure \cite{zheng2020ciou}. The ASAC arms use $\alpha=0.5$, $\beta=6$ and $\gamma_0=0.5$. The mean in the denominator includes every anchor before candidate masking, so levels with more spatial positions contribute more to this normalization.

\textbf{Assignment behavior and annealing.}
For two candidates of the same object with positive memberships, the calibration multiplies their original score ratio by $(v_{ga}/v_{gb})^{\gamma_t}$. The common denominator cancels from this ratio. Relative memberships can change the top-$k$ ranking and the normalized soft targets. The candidate budget stays fixed, while masking and conflicts between objects determine the final number of positives.

We index epochs by $t=0,\ldots,T-1$. For the schedules used here ($T>1$), the exponent starts at $\gamma_0$ and falls to zero at the final configured epoch, when the membership multiplier is one. Early stopping can leave a positive exponent. The stock assignment formula is recovered at $\gamma_t=0$ for the current predictions, which already reflect the preceding training history.

A change in assignment can move a positive example to a different level or anchor position, changing its realized regression distances. A change in regression coordinates can alter the decoded box and hence its alignment score in the next assignment. The COCO comparisons measure both pathways together when the two components are active.

\subsection{Direct-regression heads}

YOLO26s uses \code{reg\_max=1}. Its head predicts four scalar distances, and the supplied loss combines a CIoU term with L1 error on distances normalized by image width or height \cite{yolo26}. This model tests ASAC alone. Appendix~\ref{app:implementation} gives the input-resolution dependence for heads that use fitted coordinates.

% E07
\section{Experimental protocol}\label{sec:protocol}\label{loc:E07}

\subsection{Industrial domain context and dataset splits}

Two encoder-triggered monochrome line-scan cameras captured the leather surfaces ($8192\times1$ pixels, 80 kHz line rate, 7.04~$\mu$m pixel pitch). A 1800~mm linear LED source provided illumination at 6500~K. Curation removed empty annotation records, exact duplicates and conflicting duplicate groups. Images with no annotated defect remained as background examples. The resulting dataset contains 18,832 images and 64,929 boxes across 15 defect classes. The labels retain the original coordinates in normalized YOLO format. These material, acquisition and annotation choices define the provenance of the leather-domain prior; they are not merely implementation details, because changing them can change the geometric knowledge expressed by the boxes.

Most images measure $1024\times1024$ pixels. Median box width and height were 37 and 39 pixels in training and 32 and 38 in validation. In the two splits, 31.4\% and 33.3\% of boxes had area below $16^2$ pixels, respectively. At $32^2$ pixels, the proportions were 41.5\% and 43.2\%. The classes were also unevenly represented. There were 9,101 instances of head, 8,782 of white and 7,830 of nick, compared with 271 of net, 541 of paper and 919 of impress (Table~\ref{tab:leather-dataset-classes}).

All eight leather configurations were trained with seeds 0, 1 and 2 on the same 80/20 image-level split (seed 42), giving 24 runs. Table~\ref{tab:datasets} gives the image, box and background counts. Across both splits, 2,424 images were background. At the other extreme, one training image contained 173 defects. The annotated examples in Appendix~\ref{app:evidence} illustrate the crowded, low-contrast and edge-truncated cases.

COCO train2017 contains 860,001 original instance annotations \cite{mscoco}. Excluding 10,052 crowd entries, two boxes with nonpositive width or height, and five repeated image--category--box records leaves 849,942 boxes. The converted training labels contain the same count in 117,266 nonempty files. For grid fitting we take the axis-aligned envelope of each normalized polygon in these files, as the detector's label reader does. Validation has 36,781 original entries; excluding 446 crowd entries leaves 36,335 boxes. Table~\ref{tab:datasets} reports non-crowd box counts.

\begin{table}[htbp]
\centering
\caption{Datasets and evaluation roles. COCO box totals exclude crowd entries. The training total additionally excludes two boxes with nonpositive width or height and five repeated image--category--box records. Background images have no instance annotations.}\label{tab:datasets}
\footnotesize\setlength{\tabcolsep}{4pt}
\begin{tabularx}{\linewidth}{@{}P{.13\linewidth}P{.13\linewidth}P{.22\linewidth}P{.13\linewidth}Y@{}}
\toprule
Dataset & Split & Images / boxes / classes & Background images & Evaluation role \\
\midrule
Synthetic leather & Training & 15,066 / 51,603 / 15 & 1,965 & Train-only grid estimation and model fitting \\
Synthetic leather & Validation & 3,766 / 13,326 / 15 & 459 & Leather-model evaluation; image-level split \\
COCO & Training & 118,287 / 849,942 / 80 & 1,021 & Detector training and grid fitting \\
COCO & Validation & 5,000 / 36,335 / 80 & 48 & Six-arm and five-scale validation analysis \\
\bottomrule
\end{tabularx}
\end{table}

\subsection{Training configurations and comparisons}

The leather protocol specifies pretrained detectors, 1024 px inputs, four GPUs and a total batch size of 64. The SGD settings are an initial learning rate of 0.01, final rate factor of 0.01, momentum of 0.937, weight decay of $5\times10^{-4}$ and three warm-up epochs. The schedule allows up to 300 epochs with patience 50. Augmentation includes mosaic and horizontal and vertical flips, each flip with probability 0.5. We compare stock and full KGRG for YOLOv8s \cite{yolo8}, YOLO11s \cite{yolo11} and YOLO12s \cite{yolo12}, and stock and ASAC for YOLO26s.

The recorded COCO recipe specifies 500 epochs, SGD, eight GPUs, a total batch size of 256 and \code{pretrained=False}. Initial learning rate is 0.01, momentum 0.943, and DFL and classification loss weights 1.16 and 0.6. The configured copy-paste and mixup probabilities are both 0.3 and the scale augmentation setting is 0.9. For YOLOv8-L, A0 and A1 use stock coordinates, U0 and U1 use uniform coordinates on fitted support, and A2 and A3 use companded coordinates on the same support. A1, U1 and A3 enable ASAC. The N/S/M/L/X comparisons use the recorded baseline and full-method results. The L pair also appears in the six-arm comparison.

\subsection{Control structure and units of comparison}

The leather comparisons pair baseline and intervention runs by recorded seed on one image split. Detector families address architectural transfer. COCO provides one result per arm and scale, with 14 distinct configurations once the two shared L-scale entries are counted once. The recorded training commands permit resumption, so the schedule alone does not identify the initialization history or the epoch of the evaluated checkpoint.

For each leather detector, we subtract the two reported scores within each seed before calculating the mean and sample standard deviation (SD, divisor $n-1$). The available run summaries are rounded to three decimal places. We use their displayed precision throughout. Each COCO difference is a descriptive contrast between recorded runs.

\subsection{Metrics and interpretation}

For leather we report precision at the confidence threshold that maximizes the smoothed mean F1 curve, and mean average precision at an intersection-over-union (IoU) threshold of 0.50 (mAP50). COCO box AP averages ten IoU thresholds from 0.50 to 0.95. Its overall, AP50, AP75 and size-specific summaries use the 100-detection setting. Absolute scores are reported on the 0--1 scale, whereas all intervention-minus-baseline changes are reported in percent, with a score change of 0.01 written as $1\%$.

% E08
\section{Results}\label{sec:results}\label{loc:E08}

\subsection{Detection on synthetic leather}

All 12 paired leather comparisons yielded higher overall mAP50 for the intervention (Table~\ref{tab:leather-overall}). Across seeds, the gains were $(2.13\pm0.40)\%$, $(2.33\pm0.40)\%$ and $(2.40\pm0.66)\%$ for full KGRG on YOLOv8s, YOLO11s and YOLO12s. ASAC alone gained $(1.07\pm0.29)\%$ on YOLO26s. Mean precision increased by $2.33\%$, $2.33\%$, $0.47\%$ and $1.07\%$, respectively. YOLO12s lost $1.1\%$ precision in seed 0 (0.599 to 0.588), and YOLO26s lost $0.2\%$ in seed 1 (0.584 to 0.582).

\begin{table}[htbp]
\centering
\caption{Three-seed synthetic-leather validation results (3,766 images, 13,326 boxes). Entries are arithmetic mean $\pm$ sample SD over seeds 0, 1 and 2. The intervention is full KGRG for the first three models and ASAC alone for YOLO26s.}\label{tab:leather-overall}
\small\setlength{\tabcolsep}{4pt}
\begin{tabularx}{\linewidth}{@{}P{.24\linewidth}YYY@{}}
\toprule
Model & Precision & mAP50 & Intervention \\
\midrule
YOLOv8s & $0.569\pm0.009$ & $0.555\pm0.001$ & Baseline \\
YOLOv8s+KGRG & $0.593\pm0.005$ & $0.576\pm0.005$ & Full KGRG \\
YOLO11s & $0.585\pm0.004$ & $0.559\pm0.003$ & Baseline \\
YOLO11s+KGRG & $0.609\pm0.002$ & $0.583\pm0.004$ & Full KGRG \\
YOLO12s & $0.587\pm0.012$ & $0.558\pm0.003$ & Baseline \\
YOLO12s+KGRG & $0.592\pm0.009$ & $0.582\pm0.006$ & Full KGRG \\
YOLO26s & $0.577\pm0.007$ & $0.558\pm0.001$ & Baseline \\
YOLO26s+ASAC & $0.588\pm0.009$ & $0.569\pm0.002$ & ASAC only \\
\bottomrule
\end{tabularx}
\end{table}

\begin{figure}[htbp]
\centering
\includegraphics[width=.85\linewidth,height=.65\textheight,keepaspectratio]{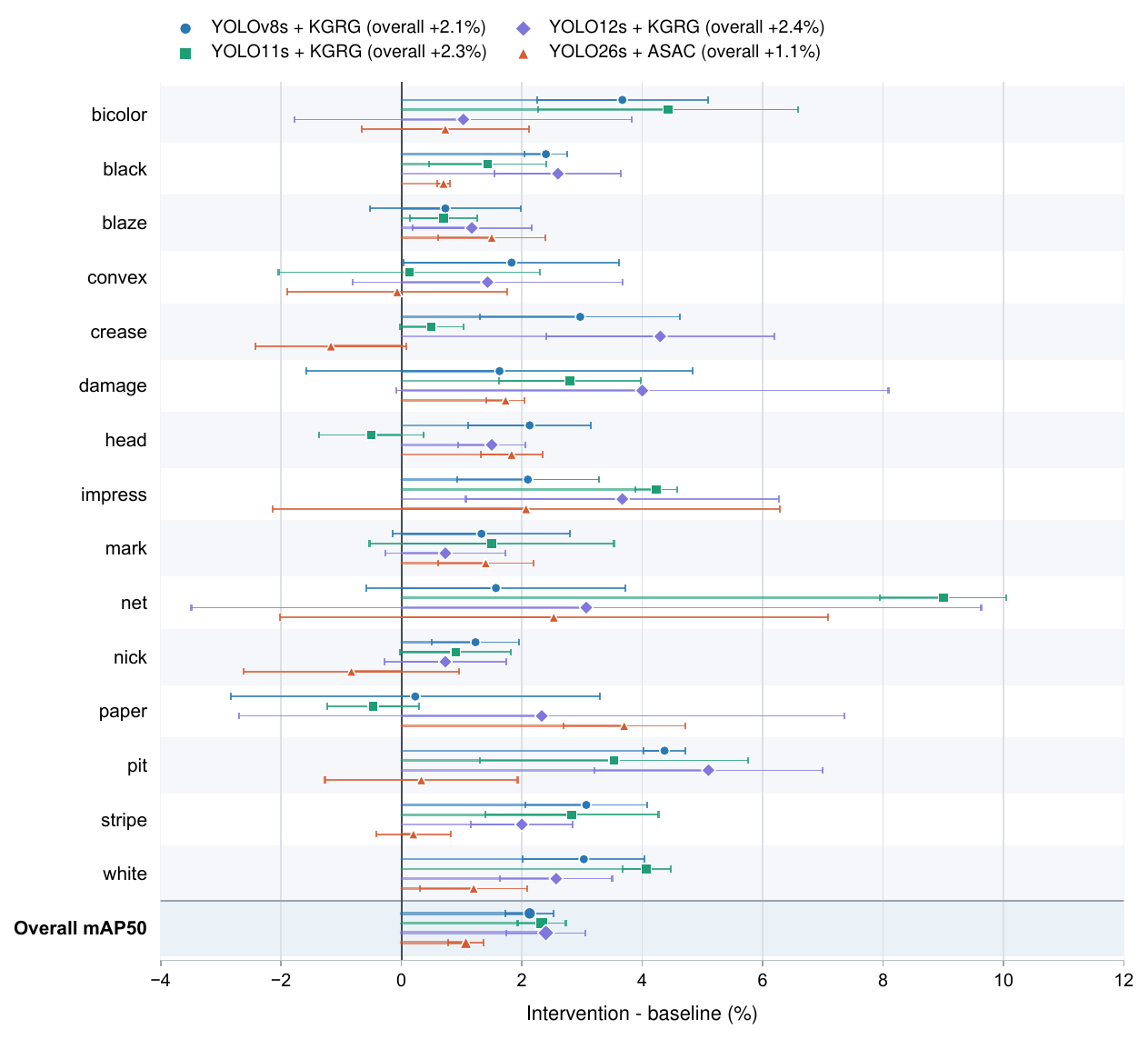}
\caption{Three-seed paired changes in synthetic-leather AP50 by class. Stems and markers show the mean within-seed intervention-minus-baseline difference; horizontal caps show the sample SD over seeds 0, 1 and 2. Values are percentages. The YOLO26s series uses ASAC alone. Numerical summaries appear in Table~\ref{tab:leather-class-summary}.}\label{fig:leather-perclass-delta}
\end{figure}

Mean class AP50 increased for 15 of 15 classes on YOLOv8s, 13 on YOLO11s and 15 on YOLO12s. Six classes (black, crease, impress, pit, stripe and white) improved in every one of the nine full-KGRG comparisons. ASAC alone increased the three-seed mean for 12 classes. Table~\ref{tab:leather-class-summary} and Fig.~\ref{fig:leather-perclass-delta} report the individual class contrasts.

\subsubsection{Class-level response patterns}

Each class estimate uses three differences on the same held-out images. This keeps between-seed variation separate from differences in class frequency.

\begin{table}[htbp]
\centering
\caption{Three-seed paired class-level AP50 changes. Each intervention cell is the mean $\pm$ sample SD of the three within-seed differences, expressed in percent. Full KGRG is evaluated on YOLOv8s/YOLO11s/YOLO12s and ASAC alone on YOLO26s.}\label{tab:leather-class-summary}
\footnotesize\setlength{\tabcolsep}{2.4pt}
\begin{tabularx}{\linewidth}{@{}lZYYYY@{}}
\toprule
Class & Validation objects & v8s KGRG $\Delta$ & 11s KGRG $\Delta$ & 12s KGRG $\Delta$ & 26s ASAC $\Delta$ \\
\midrule
bicolor & 1,192 & $(+3.67\pm1.42)\%$ & $(+4.43\pm2.16)\%$ & $(+1.03\pm2.80)\%$ & $(+0.73\pm1.39)\%$ \\
black & 1,546 & $(+2.40\pm0.35)\%$ & $(+1.43\pm0.97)\%$ & $(+2.60\pm1.05)\%$ & $(+0.70\pm0.10)\%$ \\
blaze & 551 & $(+0.73\pm1.25)\%$ & $(+0.70\pm0.56)\%$ & $(+1.17\pm0.99)\%$ & $(+1.50\pm0.89)\%$ \\
convex & 206 & $(+1.83\pm1.79)\%$ & $(+0.13\pm2.17)\%$ & $(+1.43\pm2.24)\%$ & $(-0.07\pm1.82)\%$ \\
crease & 780 & $(+2.97\pm1.66)\%$ & $(+0.50\pm0.53)\%$ & $(+4.30\pm1.90)\%$ & $(-1.17\pm1.25)\%$ \\
damage & 405 & $(+1.63\pm3.21)\%$ & $(+2.80\pm1.18)\%$ & $(+4.00\pm4.09)\%$ & $(+1.73\pm0.32)\%$ \\
head & 1,851 & $(+2.13\pm1.02)\%$ & $(-0.50\pm0.87)\%$ & $(+1.50\pm0.56)\%$ & $(+1.83\pm0.51)\%$ \\
impress & 199 & $(+2.10\pm1.18)\%$ & $(+4.23\pm0.35)\%$ & $(+3.67\pm2.60)\%$ & $(+2.07\pm4.21)\%$ \\
mark & 850 & $(+1.33\pm1.47)\%$ & $(+1.50\pm2.03)\%$ & $(+0.73\pm1.00)\%$ & $(+1.40\pm0.79)\%$ \\
net & 41 & $(+1.57\pm2.15)\%$ & $(+9.00\pm1.05)\%$ & $(+3.07\pm6.56)\%$ & $(+2.53\pm4.55)\%$ \\
nick & 1,547 & $(+1.23\pm0.72)\%$ & $(+0.90\pm0.92)\%$ & $(+0.73\pm1.01)\%$ & $(-0.83\pm1.79)\%$ \\
paper & 111 & $(+0.23\pm3.06)\%$ & $(-0.47\pm0.76)\%$ & $(+2.33\pm5.03)\%$ & $(+3.70\pm1.01)\%$ \\
pit & 617 & $(+4.37\pm0.35)\%$ & $(+3.53\pm2.23)\%$ & $(+5.10\pm1.90)\%$ & $(+0.33\pm1.60)\%$ \\
stripe & 1,513 & $(+3.07\pm1.01)\%$ & $(+2.83\pm1.44)\%$ & $(+2.00\pm0.85)\%$ & $(+0.20\pm0.62)\%$ \\
white & 1,917 & $(+3.03\pm1.01)\%$ & $(+4.07\pm0.40)\%$ & $(+2.57\pm0.93)\%$ & $(+1.20\pm0.89)\%$ \\

\textbf{Overall mAP50} & \textbf{13,326} & $\mathbf{(+2.13\pm0.40)\%}$ & $\mathbf{(+2.33\pm0.40)\%}$ & $\mathbf{(+2.40\pm0.66)\%}$ & $\mathbf{(+1.07\pm0.29)\%}$ \\
\bottomrule
\end{tabularx}
\end{table}

YOLO11s recorded mean losses for head ($-0.50\%$) and paper ($-0.47\%$). Net had only 41 validation objects in 15 images. Its estimated gains ranged from $(1.57\pm2.15)\%$ on YOLOv8s to $(9.00\pm1.05)\%$ on YOLO11s. On YOLO12s its mean was $3.07\%$ with an SD of $6.56\%$. These SDs describe training variation on the same 41 objects.

For ASAC on YOLO26s, the negative mean changes were convex ($-0.07\%$), crease ($-1.17\%$) and nick ($-0.83\%$). Only black and white improved in all 12 paired comparisons across the four families. Variation across architectures and seeds limits inference about the morphology of the defects that benefit.

% E09
\subsection{Six-arm comparison on COCO}\label{loc:E09}

YOLOv8-L scored 0.529 AP with stock training, 0.537 with ASAC, 0.535 with the fitted grid and 0.540 with both (Table~\ref{tab:coco-ablation}). The observed difference in differences was $-0.3\%$ AP. Among the six runs, A3 had the highest AP50, AP75 and small-object AP, A2 the highest medium-object AP, and A1 the highest large-object AP.

\begin{table}[htbp]
\centering
\caption{COCO validation results for six YOLOv8-L configurations under the recorded 500-epoch schedule. A0/A1 use stock coordinates, A2/A3 use fitted companded coordinates, and U0/U1 use uniform coordinates on the same fitted support. A1, A3 and U1 include ASAC. AP values are on the 0--1 scale.}\label{tab:coco-ablation}
\small\setlength{\tabcolsep}{4pt}
\begin{tabularx}{\linewidth}{@{}lYYYYYY@{}}
\toprule
Arm & AP & AP50 & AP75 & APs & APm & APl \\
\midrule
A0 & 0.529 & 0.696 & 0.579 & 0.354 & 0.584 & 0.698 \\
A1 & 0.537 & 0.707 & 0.587 & 0.356 & 0.587 & 0.704 \\
A2 & 0.535 & 0.703 & 0.585 & 0.360 & 0.591 & 0.695 \\
A3 & 0.540 & 0.709 & 0.591 & 0.365 & 0.589 & 0.697 \\
U0 & 0.532 & 0.692 & 0.584 & 0.356 & 0.586 & 0.696 \\
U1 & 0.536 & 0.707 & 0.586 & 0.359 & 0.588 & 0.697 \\
\bottomrule
\end{tabularx}
\end{table}

Table~\ref{tab:coco-interactions} separates endpoint-range and interior-spacing effects at matched support. The support contrasts are U0--A0 without ASAC and U1--A1 with ASAC; the nonuniform-spacing contrasts are A2--U0 and A3--U1. All contrasts are reported in percent and calculated from the displayed three-decimal, single-run results.

\begin{table}[htbp]
\centering
\caption{Same-support decomposition of the COCO geometry effect. Support contrasts compare uniform fitted-support grids with stock grids; spacing contrasts compare companded and uniform nodes at the same fitted support. All entries are percentages.}\label{tab:coco-interactions}
\footnotesize\setlength{\tabcolsep}{2.5pt}
\begin{tabularx}{\linewidth}{@{}lYYYYY@{}}
\toprule
Metric & Support without ASAC & Support with ASAC & Nonuniform without ASAC & Nonuniform with ASAC & Full gain over A0 \\
\midrule
AP & $+0.3\%$ & $-0.1\%$ & $+0.3\%$ & $+0.4\%$ & $+1.1\%$ \\
AP50 & $-0.4\%$ & $0.0\%$ & $+1.1\%$ & $+0.2\%$ & $+1.3\%$ \\
AP75 & $+0.5\%$ & $-0.1\%$ & $+0.1\%$ & $+0.5\%$ & $+1.2\%$ \\
APs & $+0.2\%$ & $+0.3\%$ & $+0.4\%$ & $+0.6\%$ & $+1.1\%$ \\
APm & $+0.2\%$ & $+0.1\%$ & $+0.5\%$ & $+0.1\%$ & $+0.5\%$ \\
APl & $-0.2\%$ & $-0.7\%$ & $-0.1\%$ & $0.0\%$ & $-0.1\%$ \\
\bottomrule
\end{tabularx}
\end{table}

At fixed endpoints, nonuniform spacing exceeded uniform spacing by $0.3\%$ AP without ASAC and $0.4\%$ with ASAC. The corresponding small-object changes were $0.4\%$ and $0.6\%$. With uniform nodes, changing the support moved overall AP by $+0.3\%$ without ASAC and $-0.1\%$ with ASAC. For large objects, each spacing contrast was zero or negative at the recorded precision.

\subsection{Paired results across five YOLOv8 model scales}

Across YOLOv8 sizes N, S, M, L and X, the paired overall AP gains were $0.8\%$, $0.9\%$, $1.3\%$, $1.1\%$ and $0.9\%$ (Table~\ref{tab:coco-scales}). The M model had the largest gain. AP50, AP75 and AP for small and medium objects increased in every pair. Large-object AP fell by $0.1\%$ for L and X. The L rows in Tables~\ref{tab:coco-ablation} and~\ref{tab:coco-scales} report the same values. Table~\ref{tab:coco-scales-ap} gives the underlying scores.

\begin{table}[htbp]
\centering
\caption{COCO baseline and full-KGRG pairs under the recorded 500-epoch schedule. Each $\Delta$ is full KGRG minus the baseline of the same size and is expressed in percent.}\label{tab:coco-scales}
\footnotesize\setlength{\tabcolsep}{2.4pt}
\begin{tabularx}{\linewidth}{@{}lYYYYYYYY@{}}
\toprule
Scale & Baseline AP & KGRG AP & $\Delta$AP & $\Delta$AP50 & $\Delta$AP75 & $\Delta$APs & $\Delta$APm & $\Delta$APl \\
\midrule
N & 0.372 & 0.380 & $+0.8\%$ & $+1.6\%$ & $+0.2\%$ & $+0.3\%$ & $+0.4\%$ & $+0.2\%$ \\
S & 0.449 & 0.458 & $+0.9\%$ & $+1.6\%$ & $+1.0\%$ & $+2.3\%$ & $+1.0\%$ & $+0.8\%$ \\
M & 0.502 & 0.515 & $+1.3\%$ & $+1.2\%$ & $+1.3\%$ & $+1.7\%$ & $+0.6\%$ & $+1.8\%$ \\
L & 0.529 & 0.540 & $+1.1\%$ & $+1.3\%$ & $+1.2\%$ & $+1.1\%$ & $+0.5\%$ & $-0.1\%$ \\
X & 0.539 & 0.548 & $+0.9\%$ & $+0.5\%$ & $+0.9\%$ & $+1.3\%$ & $+0.3\%$ & $-0.1\%$ \\
\bottomrule
\end{tabularx}
\end{table}

\textbf{Metric- and scale-resolved interpretation.}
Across the five model sizes, the unweighted mean change was $1.00\%$ for overall AP and $1.34\%$ for small-object AP. Each model size counts once in this calculation.

The individual pairs also reveal heterogeneous localization responses. The N model improves AP50 by $1.6\%$ but AP75 by only $0.2\%$, whereas the M model improves AP50 and AP75 by $1.2\%$ and $1.3\%$, respectively. The S model has the largest small-object gain ($2.3\%$), and M has both the largest overall gain ($1.3\%$) and the largest large-object gain ($1.8\%$). There is therefore no monotonic rule stating that a smaller or larger detector must benefit more.

The AP values in Tables~\ref{tab:coco-ablation} and~\ref{tab:coco-scales-ap} are the recorded validation summaries. Appendix~\ref{app:implementation} describes the separate reconstruction of the coordinates used in Fig.~\ref{fig:coco-train-grid}.

% E10
\section{Discussion}\label{sec:discussion}\label{loc:E10}

\subsection{Attributing gains to coordinate and assignment knowledge}

All three fitted COCO endpoints lie below the stock endpoint of 15. For the same positive side distance, a shorter support can only preserve or increase upper-tail clipping. Its possible advantage is finer spacing elsewhere, which changes how a probability displacement translates into edge movement. The matched-support controls therefore provide the central evidence for coordinate knowledge: companded nodes outperform uniform nodes at the same endpoints, although the observed single-run differences are small. Similarly, ASAC gains with stock coordinates and with direct regression support an assignment effect that does not depend on fitted nodes. Measuring the clipping frequency of assigned positives and their interval-specific probability errors would test the proposed coordinate mechanism more directly.

\subsection{Task-level transfer versus domain-specific validity}

The leather and COCO results support different levels of the knowledge claim. On leather, the fitted distribution is a domain prior: it summarizes defect geometry under one material, acquisition setting and annotation protocol. The repeated gains show that this prior is useful on the held-out images from that setting. They do not show that the same numerical grid represents release paper, intermediate substrates or finished products.

On COCO, the numerical values and defect semantics of the leather prior are absent. What transfers is the task-level principle of estimating regression geometry and scale membership from training annotations. Improvements across detector sizes and the same-support controls support this broader task interpretation, but the absence of repeated COCO runs limits the strength of that evidence. Task knowledge is therefore the transferable construction; domain knowledge is each dataset- and protocol-specific instantiation.

\subsection{Generalization across inspection contexts}

Table~\ref{tab:domain-shift} expresses deployment differences as potential domain shift rather than as an integration checklist. A change in material, station or annotation convention can change the object-scale distribution and hence the fitted prior. The appropriate scientific question is whether the prior remains valid and whether the construction still helps after refitting.

\begin{table}[htbp]
\centering
\caption{Inspection contexts interpreted as domain-knowledge shift. The four contexts identify possible changes in geometric statistics and the corresponding validation requirement; they are not separately measured performance claims.}\label{tab:domain-shift}
\footnotesize\setlength{\tabcolsep}{3.5pt}
\begin{tabularx}{\linewidth}{@{}P{.18\linewidth}P{.37\linewidth}Y@{}}
\toprule
Inspection context & Domain knowledge that may change & Required test of prior validity \\
\midrule
Incoming material & Release-paper defect definitions and their size distribution & Compare transferred and refitted grids on independently held-out material \\
Intermediate substrate & Base-cloth morphology, including yarn ends, holes and wrinkles & Estimate a substrate-specific distribution and test whether its scale strata remain nondegenerate \\
In-line production & Web-defect geometry under the line's imaging and annotation conditions & Validate on independent rolls or batches and report scale-resolved localization under the operating protocol \\
Finished product & Roll, sheet and cut-piece defect definitions and acceptance-relevant annotation conventions & Refit when annotations change and evaluate against finished-product criteria rather than assuming transfer \\
\bottomrule
\end{tabularx}
\end{table}

This interpretation also clarifies why a single aggregate metric cannot establish domain transfer. For example, the YOLO12s seed-0 pair gained mAP50 while precision decreased from 0.599 to 0.588. That observation does not measure production value; it shows that the utility of a domain prior depends on the evaluation question as well as the fitted geometry. Claims for another inspection context require annotations and outcomes from that context.

\subsection{Why the observed effects need not be uniform}

AP combines localization, classification and ranking. Two defects with similar box area can differ greatly in aspect ratio or boundary visibility. The six classes with positive changes in all nine full-KGRG comparisons show repeated sign agreement on this validation split. Relating those gains to shape would require aspect-ratio or boundary-quality measurements on the same objects.

Centered fitting proxies also differ from realized targets because task-aligned training can select off-center anchors and levels outside the fitting stratum. ASAC changes this assignment process, providing a plausible interaction pathway. On COCO, scale-specific aggregation adds another source of heterogeneity: ASAC has positive large-object contrasts in both grid settings, whereas the fitted-grid contrasts are negative. Class-resolved and scale-resolved metrics are consequently necessary alongside aggregate AP.

\subsection{Falsifiability and scope of the knowledge claim}

The formulation makes several predictions that can be tested rather than relying on the label ``knowledge-guided.'' At equal support, nonuniform coordinates should retain an advantage over uniform coordinates if interior geometry contributes beyond endpoint selection. ASAC should remain useful when the coordinate grid is stock or regression is direct if scale membership acts through assignment. Finally, a grid transferred to a changed material or annotation protocol should not be assumed to help; refitting should matter when the underlying scale distribution changes. The present experiments provide partial evidence for the first two predictions, but do not test the third across independent leather domains.

Accordingly, we use \emph{knowledge-guided} to mean constrained by explicit, annotation-derived task and domain structure. We do not claim expert reasoning, semantic knowledge or a universal industrial prior. The method's engineering details serve reproducibility; the scientific claim concerns when geometric priors improve regression and assignment, and where their validity ends.

\subsection{Limits of the evaluation}\label{sec:limitations}

All leather repeats used the same image-level split. Neighboring images from the same roll can share texture and acquisition conditions. Roll or batch identifiers would allow an evaluation on independently held-out material. A second qualification concerns training randomness. The ASAC prepass seeds Python's random generator and restores the NumPy and CPU PyTorch states, but leaves the Python state advanced. Pairing by nominal seed therefore does not guarantee identical subsequent augmentation streams. The recorded COCO results provide no estimate of between-seed variation.

Only the three DFL-based leather models test the full method. YOLO26s evaluates ASAC with a different regression head. On COCO, the five model sizes all belong to YOLOv8. Transfer to a new inspection line, material, labeling protocol or detector family remains an empirical question.

The metric scope further limits the conclusion. Leather mAP50 measures detection at IoU 0.50 and does not establish improved localization at stricter thresholds. Its precision values describe the evaluator-selected operating point rather than a fixed production threshold. COCO provides AP75 and scale-resolved AP, but those results cannot be transferred numerically to leather. The two datasets answer complementary questions without supplying a common metric profile.

The design-space coverage remains incomplete despite the new same-support controls. The study does not independently sweep support quantiles, tail margins, node cardinalities, compander families or ASAC schedules. The added U0/U1 comparisons isolate support and spacing at the selected configuration; they do not identify an optimum over the wider design space.

% E11
\section{Conclusion}\label{sec:conclusion}\label{loc:E11}

This study reframes distributional box regression as a use of task and domain knowledge. Task knowledge is the scale and localization structure induced by annotations, input resolution and feature strides; domain knowledge is its inspection-specific instantiation under a particular material, acquisition setting and annotation protocol. KGRG encodes this structure in per-level regression coordinates, while ASAC uses it to calibrate candidate assignment. Neither component requires an external knowledge base or expert-authored rules.

On one synthetic-leather validation split, all three seed pairs improved in overall mAP50 for each of three DFL-based detectors, with mean gains of $2.13\%$, $2.33\%$ and $2.40\%$. ASAC alone gained $1.07\%$ on YOLO26s. Across five YOLOv8 sizes on COCO, full KGRG exceeded the matched baseline by $0.8\%$--$1.3\%$ AP. The six-arm YOLOv8-L comparison placed the companded grid above the uniform grid at the same endpoints in both assignment settings. Together, these results support the transferability of the task-level construction and the value of its leather-domain instantiation, while leaving cross-material and cross-station validity unresolved. Independent production rolls, repeated COCO runs and explicit measurements of clipping and probability error would provide stronger tests of the proposed knowledge mechanisms.

\section*{Data and code availability}

COCO 2017 images and annotations are available at \url{https://cocodataset.org/#download}. The source code and the full industrial images and instance labels will be made publicly available upon publication.

\section*{Declaration of generative AI and AI-assisted technologies in the manuscript preparation process}

During the preparation of this manuscript, the authors used AI-assisted tools for language polishing, narrative restructuring and \LaTeX{} formatting. The authors reviewed and edited the content as necessary and take full responsibility for the final manuscript.

\appendix
\renewcommand{\thesection}{\Alph{section}}
\makeatletter
\let\originalseccntformat\@seccntformat
\renewcommand{\@seccntformat}[1]{\ifstrequal{#1}{section}{Appendix~}{}\originalseccntformat{#1}}
\makeatother
\counterwithin{figure}{section}
\counterwithin{table}{section}
\counterwithin{equation}{section}
\counterwithin{algorithm}{section}
\renewcommand{\theHsection}{appendix.\Alph{section}}
\renewcommand{\theHfigure}{appendix.\Alph{section}.\arabic{figure}}
\renewcommand{\theHtable}{appendix.\Alph{section}.\arabic{table}}
\renewcommand{\theHequation}{appendix.\Alph{section}.\arabic{equation}}
\providecommand{\theHalgorithm}{}
\renewcommand{\theHalgorithm}{appendix.\Alph{section}.\arabic{algorithm}}

% E12
\section{Implementation and reproducibility}\label{app:implementation}\label{loc:E12}

\subsection{Training, validation and restoration of the grid}

Algorithm~\ref{alg:grid} describes the fitted-grid path. The code builds the centers from the training dataset and attaches them to the detection head and the exponential moving average (EMA) copy. The loss reads the level-specific centers for its soft targets and differentiable box decoding. At inference the detection head projects the distributions onto the same coordinates.

\begin{algorithm}[htbp]
\caption{Construction and use of a train-only regression grid}\label{alg:grid}
\begin{algorithmic}[1]
\State Take training labels, input size $I$, strides $\{s_\ell\}$ and $R=16$.
\State Convert normalized widths and heights to proxy pixels. Compute the empirical scale edges and assign strata by Eq.~\eqref{eq:stratify}.
\State For each level, pool half-side distances by Eq.~\eqref{eq:proxy} and set its support by Eq.~\eqref{eq:support}.
\State Fit the floored lognormal parameters. Apply truncated quantiles, the cumulative maximum and the index perturbation. Rescale, then set the first node to zero, as in Eq.~\eqref{eq:compander}.
\State Attach the node tensor to the training head and the available EMA copy. Write the fit summary and the rounded list of nodes to \code{qdfl\_init.json}.
\State Use the selected level's nodes for supervision and decoding. Enable the annealed assignment factor only in arms that include ASAC.
\end{algorithmic}
\end{algorithm}

The JSON summary includes \code{beta}, \code{qmode}, \code{lognorm\_fit} and centers rounded to four decimal places. The runtime tensor is registered with \code{persistent=False}. A bare PyTorch \code{state\_dict} therefore omits this buffer. A checkpoint that serializes a full EMA module can carry the buffer at the checkpoint precision. Reloading the JSON requires an explicit restoration step. For repeat evaluation or export, compare the level order, shape and numerical values against the training or EMA reference at a stated tolerance before using the model.

\subsection{Input resolution and fixed perturbations}
Consider two fits to identical normalized training boxes and strides at input sizes $I$ and $\lambda I$, with unchanged strata and inactive log guards and support floors at both sizes. Proxy lengths and $a_\ell$ scale by $\lambda$. The fitted log mean shifts by $\log\lambda$, the log standard deviation stays fixed and the raw mid-quantiles obey $r'_k=\lambda r_k$. The implemented interior nodes, however, also depend on the fixed $\epsilon$ of Eq.~\eqref{eq:compander}:

\begin{equation}\label{eq:equivariance}
c_k^{(\ell)}(\lambda I)
=\lambda a_\ell\,\frac{\lambda b_k+\epsilon k}{\lambda b_K+\epsilon K},
\qquad 0<k<K .
\end{equation}

The ideal construction with $\epsilon=0$ is exactly scale-equivariant under these conditions. With a fixed additive perturbation, interior nodes are approximately equivariant when the perturbation is small relative to the raw nodes. An active support floor can change even the endpoint relationship. A new training configuration can fit a grid at its own resolution. For an already fitted detector, changing node coordinates at inference would change the interpretation of its logits.

\subsection{Provenance of the COCO grid and scores}
We reconstructed the COCO coordinates from the converted train2017 polygon labels at 640 px. The two internal log-scale boundaries are 3.733 and 4.771, and each stratum contains 283,314 boxes. The P3, P4 and P5 endpoints are 7.697, 10.481 and 10.500 stride units. Figure~\ref{fig:coco-train-grid} uses these 48 reconstructed coordinates. This calculation depends on the training labels, input size and strides. The AP summaries in Appendix~\ref{app:evidence} additionally depend on the fitted weights, predictions and evaluation settings.

% E13
\section{Full validation results and annotated examples}\label{app:evidence}\label{loc:E13}

\subsection{Complete COCO pairs}

Table~\ref{tab:coco-scales-ap} gives all six validation AP metrics for each stock/full-KGRG model pair used in Table~\ref{tab:coco-scales}.

\begin{table}[htbp]
\centering
\caption{Full COCO validation AP results for the five model pairs.}\label{tab:coco-scales-ap}
\small\setlength{\tabcolsep}{4pt}
\begin{tabularx}{\linewidth}{@{}llYYYYYY@{}}
\toprule
Scale & Model & AP & AP50 & AP75 & APs & APm & APl \\
\midrule
N & Baseline & 0.372 & 0.520 & 0.407 & 0.185 & 0.409 & 0.535 \\
N & KGRG & 0.380 & 0.536 & 0.409 & 0.188 & 0.413 & 0.537 \\
S & Baseline & 0.449 & 0.613 & 0.488 & 0.260 & 0.499 & 0.610 \\
S & KGRG & 0.458 & 0.629 & 0.498 & 0.283 & 0.509 & 0.618 \\
M & Baseline & 0.502 & 0.670 & 0.550 & 0.322 & 0.559 & 0.665 \\
M & KGRG & 0.515 & 0.682 & 0.563 & 0.339 & 0.565 & 0.683 \\
L & Baseline & 0.529 & 0.696 & 0.579 & 0.354 & 0.584 & 0.698 \\
L & KGRG & 0.540 & 0.709 & 0.591 & 0.365 & 0.589 & 0.697 \\
X & Baseline & 0.539 & 0.708 & 0.591 & 0.360 & 0.594 & 0.710 \\
X & KGRG & 0.548 & 0.713 & 0.600 & 0.373 & 0.597 & 0.709 \\
\bottomrule
\end{tabularx}
\end{table}

\subsection{Synthetic-leather class distribution}

Table~\ref{tab:leather-dataset-classes} counts class instances and the images that contain them. A multi-class image contributes to the image count for each class it contains. The split also includes 1,965 training and 459 validation images with no labeled defects.

\begin{table}[htbp]
\centering
\caption{Synthetic-leather class counts for the fixed image-level 80/20 split (18,832 images).}\label{tab:leather-dataset-classes}
\small\setlength{\tabcolsep}{4pt}
\begin{tabularx}{\linewidth}{@{}lYYYYY@{}}
\toprule
Class & Train objects & Validation objects & Total objects & Train images & Validation images \\
\midrule
bicolor & 4,556 & 1,192 & 5,748 & 779 & 195 \\
black & 5,919 & 1,546 & 7,465 & 3,124 & 781 \\
blaze & 2,148 & 551 & 2,699 & 798 & 200 \\
convex & 754 & 206 & 960 & 490 & 123 \\
crease & 3,179 & 780 & 3,959 & 767 & 192 \\
damage & 1,779 & 405 & 2,184 & 511 & 128 \\
head & 7,250 & 1,851 & 9,101 & 1,527 & 382 \\
impress & 720 & 199 & 919 & 110 & 28 \\
mark & 3,686 & 850 & 4,536 & 1,417 & 354 \\
net & 230 & 41 & 271 & 60 & 15 \\
nick & 6,283 & 1,547 & 7,830 & 1,851 & 463 \\
paper & 430 & 111 & 541 & 311 & 78 \\
pit & 2,035 & 617 & 2,652 & 934 & 234 \\
stripe & 5,769 & 1,513 & 7,282 & 1,349 & 337 \\
white & 6,865 & 1,917 & 8,782 & 2,659 & 665 \\
\bottomrule
\end{tabularx}
\end{table}

\subsection{Per-class synthetic-leather AP50}

Table~\ref{tab:leather-per-class-map50} retains the seed-0 class values as a run-level reference; the three-seed paired summaries are reported in Table~\ref{tab:leather-class-summary}. Its Mean row is therefore the seed-0 overall mAP50, not the three-seed mean in Table~\ref{tab:leather-overall}. Each entry is independently rounded to three decimals. Averaging the displayed class entries can consequently differ from the reported mean by 0.001.

\begin{table}[htbp]
\centering
\caption{Seed-0 synthetic-leather AP50 by class, retained as a run-level reference. B, K and A denote baseline, full KGRG and ASAC alone. The column labels identify the detector families used in the paired comparisons. Three-seed paired summaries appear in Table~\ref{tab:leather-class-summary}.}\label{tab:leather-per-class-map50}
\footnotesize\setlength{\tabcolsep}{2.4pt}
\begin{tabularx}{\linewidth}{@{}P{.12\linewidth}ZZZZZZZZ@{}}
\toprule
Class & \makecell{v8s\\B} & \makecell{v8s\\K} & \makecell{11s\\B} & \makecell{11s\\K} & \makecell{12s\\B} & \makecell{12s\\K} & \makecell{26s\\B} & \makecell{26s\\A} \\
\midrule
bicolor & 0.537 & 0.590 & 0.563 & 0.605 & 0.576 & 0.604 & 0.556 & 0.548 \\
black & 0.687 & 0.709 & 0.704 & 0.710 & 0.692 & 0.719 & 0.699 & 0.707 \\
blaze & 0.550 & 0.543 & 0.540 & 0.553 & 0.547 & 0.552 & 0.520 & 0.525 \\
convex & 0.528 & 0.567 & 0.562 & 0.555 & 0.540 & 0.544 & 0.563 & 0.582 \\
crease & 0.435 & 0.447 & 0.436 & 0.439 & 0.430 & 0.468 & 0.437 & 0.413 \\
damage & 0.452 & 0.438 & 0.455 & 0.493 & 0.410 & 0.477 & 0.463 & 0.478 \\
head & 0.800 & 0.814 & 0.821 & 0.826 & 0.835 & 0.851 & 0.814 & 0.831 \\
impress & 0.663 & 0.687 & 0.634 & 0.673 & 0.663 & 0.701 & 0.606 & 0.583 \\
mark & 0.461 & 0.463 & 0.474 & 0.471 & 0.479 & 0.475 & 0.453 & 0.473 \\
net & 0.490 & 0.527 & 0.492 & 0.592 & 0.611 & 0.584 & 0.585 & 0.610 \\
nick & 0.453 & 0.470 & 0.466 & 0.477 & 0.462 & 0.463 & 0.447 & 0.454 \\
paper & 0.663 & 0.642 & 0.684 & 0.674 & 0.595 & 0.665 & 0.637 & 0.676 \\
pit & 0.481 & 0.528 & 0.491 & 0.512 & 0.457 & 0.524 & 0.477 & 0.496 \\
stripe & 0.448 & 0.467 & 0.461 & 0.473 & 0.466 & 0.477 & 0.440 & 0.437 \\
white & 0.659 & 0.680 & 0.661 & 0.704 & 0.649 & 0.664 & 0.673 & 0.688 \\
\textbf{Mean} & \textbf{0.554} & \textbf{0.571} & \textbf{0.563} & \textbf{0.584} & \textbf{0.561} & \textbf{0.584} & \textbf{0.558} & \textbf{0.567} \\
\bottomrule
\end{tabularx}
\end{table}

\subsection{Annotated leather examples}

\begin{figure}[htbp]
\centering
\includegraphics[width=.98\linewidth,height=.65\textheight,keepaspectratio]{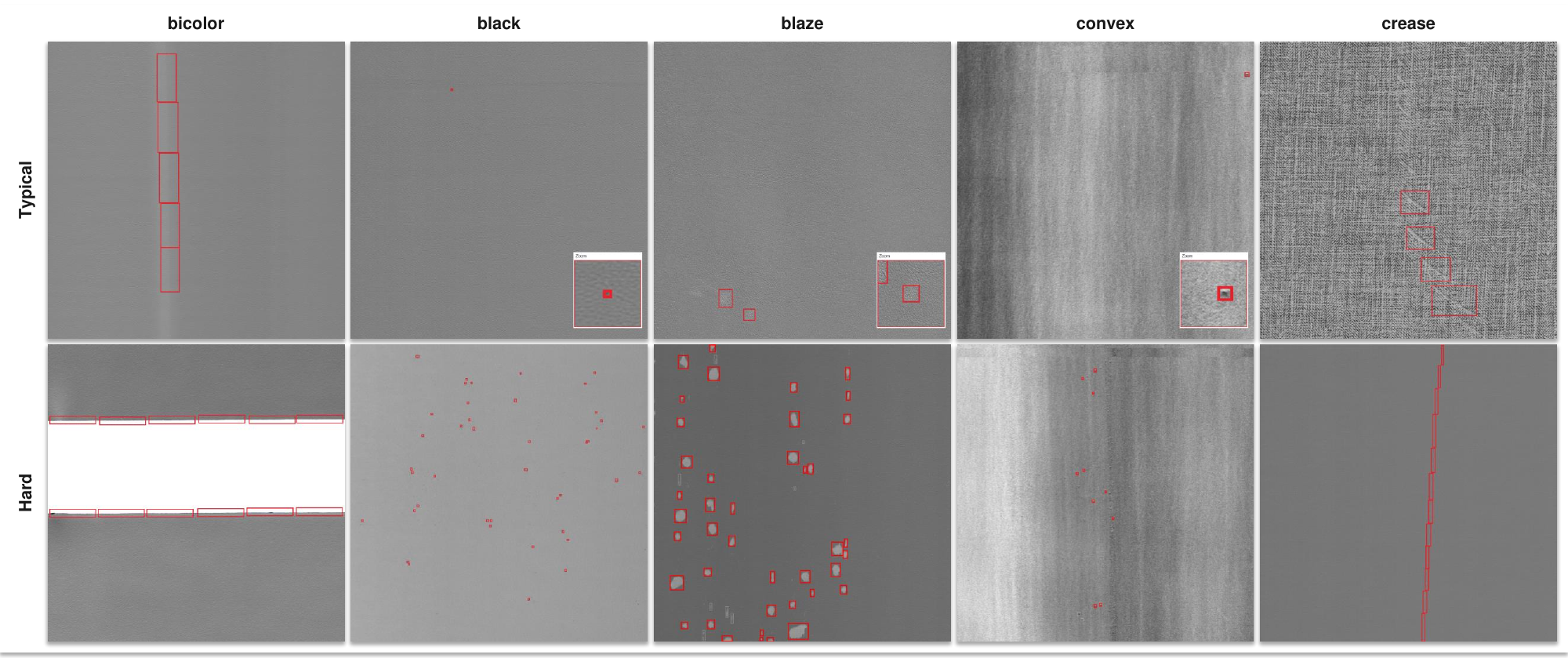}
\caption{Annotated examples of bicolor, black, blaze, convex and crease. Difficult cases include crowded, tiny and elongated defects.}\label{fig:leather-examples-1}
\end{figure}

\begin{figure}[htbp]
\centering
\includegraphics[width=.98\linewidth,height=.65\textheight,keepaspectratio]{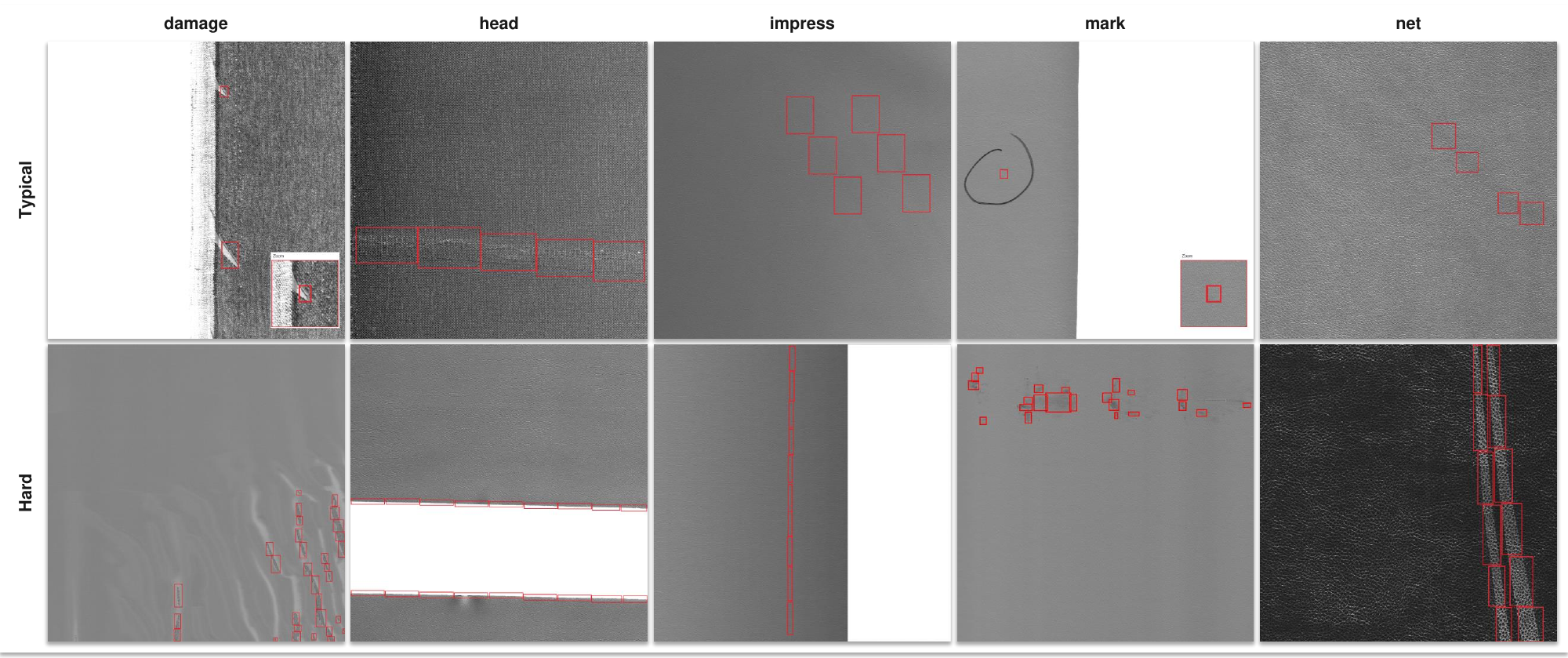}
\caption{Annotated examples of damage, head, impress, mark and net. Difficult cases include dense clusters, elongated structures, small defects and edge truncation.}\label{fig:leather-examples-2}
\end{figure}

\begin{figure}[htbp]
\centering
\includegraphics[width=.98\linewidth,height=.65\textheight,keepaspectratio]{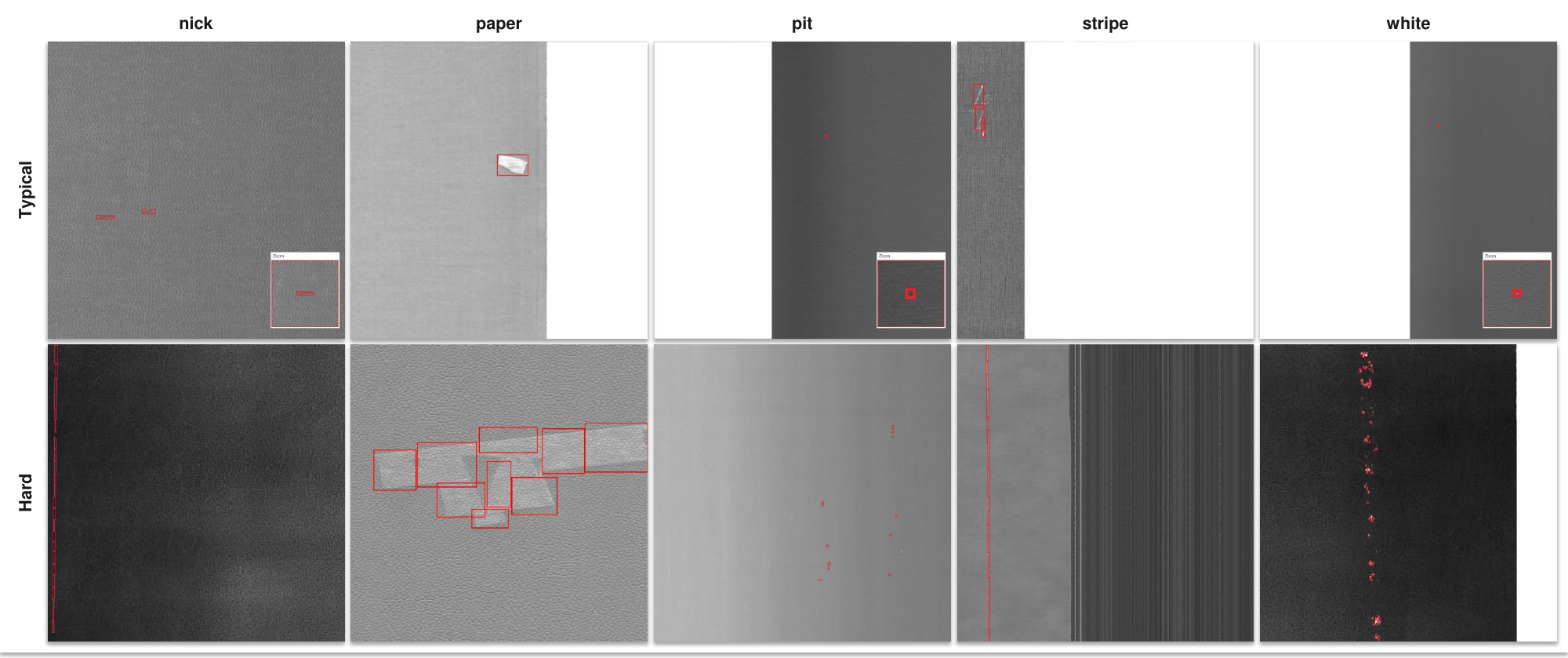}
\caption{Annotated examples of nick, paper, pit, stripe and white. Difficult cases include densely packed, very small, elongated and edge-truncated defects.}\label{fig:leather-examples-3}
\end{figure}

Figures~\ref{fig:leather-examples-1}--\ref{fig:leather-examples-3} illustrate the 15 classes. Each column pairs a typical example (top) with a difficult example (bottom). Red boxes mark ground-truth annotations, and selected panels contain enlarged details. The panels illustrate the annotation task and contain no model predictions.

\FloatBarrier

\bibliographystyle{elsarticle-num} 
\bibliography{references.bib}

@article{surface,
  title   = {Surface Defect Detection Methods for Industrial Products: A Review},
  author  = {Chen, Yajun and Ding, Yuanyuan and Zhao, Fan and Zhang, Erhu and Wu, Zhangnan and Shao, Linhao},
  journal = {Applied Sciences},
  year    = {2021},
  volume  = {11},
  number  = {16},
  eid   = {7657},
  doi     = {10.3390/app11167657}
}

@article{iadsurvey,
  title   = {Deep Industrial Image Anomaly Detection: A Survey},
  author  = {Liu, Jiaqi and Xie, Guoyang and Wang, Jinbao and Li, Shangnian and Wang, Chengjie and Zheng, Feng and Jin, Yaochu},
  journal = {Machine Intelligence Research},
  year    = {2024},
  volume  = {21},
  number  = {1},
  pages   = {104--135},
  doi     = {10.1007/s11633-023-1459-z}
}

@article{he2020neudet,
  title   = {An End-to-End Steel Surface Defect Detection Approach via Fusing Multiple Hierarchical Features},
  author  = {He, Yu and Song, Kechen and Meng, Qinggang and Yan, Yunhui},
  journal = {IEEE Transactions on Instrumentation and Measurement},
  year    = {2020},
  volume  = {69},
  number  = {4},
  pages   = {1493--1504},
  doi     = {10.1109/TIM.2019.2915404}
}

@article{lv2020gc10det,
  title   = {Deep Metallic Surface Defect Detection: The New Benchmark and Detection Network},
  author  = {Lv, Xiaoming and Duan, Fajie and Jiang, Jia-jia and Fu, Xiao and Gan, Lin},
  journal = {Sensors},
  year    = {2020},
  volume  = {20},
  number  = {6},
  eid   = {1562},
  doi     = {10.3390/s20061562}
}

@article{zhang2024dspyolo,
  title   = {{DsP-YOLO}: An Anchor-Free Network with {DsPAN} for Small Object Detection of Multiscale Defects},
  author  = {Zhang, Yan and Zhang, Haifeng and Huang, Qingqing and Han, Yan and Zhao, Minghang},
  journal = {Expert Systems with Applications},
  year    = {2024},
  volume  = {241},
  eid   = {122669},
  doi     = {10.1016/j.eswa.2023.122669}
}

@inproceedings{li2020gfl,
  title     = {Generalized Focal Loss: Learning Qualified and Distributed Bounding Boxes for Dense Object Detection},
  author    = {Li, Xiang and Wang, Wenhai and Wu, Lijun and Chen, Shuo and Hu, Xiaolin and Li, Jun and Tang, Jinhui and Yang, Jian},
  booktitle = {Advances in Neural Information Processing Systems 33},
  year      = {2020},
  pages     = {21002--21012},
  url       = {https://proceedings.neurips.cc/paper/2020/hash/f0bda020d2470f2e74990a07a607ebd9-Abstract.html}
}

@inproceedings{mscoco,
  title={{Microsoft COCO}: Common objects in context},
  author={Lin, Tsung-Yi and Maire, Michael and Belongie, Serge and Hays, James and Perona, Pietro and Ramanan, Deva and Doll{\'a}r, Piotr and Zitnick, C Lawrence},
  booktitle={Computer Vision--ECCV 2014: 13th European Conference, Zurich, Switzerland, September 6-12, 2014, Proceedings, Part V},
  pages={740--755},
  year={2014},
  publisher={Springer},
  doi={10.1007/978-3-319-10602-1_48}
}

@inproceedings{tian2019fcos,
  title     = {{FCOS}: Fully Convolutional One-Stage Object Detection},
  author    = {Tian, Zhi and Shen, Chunhua and Chen, Hao and He, Tong},
  booktitle = {Proceedings of the IEEE/CVF International Conference on Computer Vision (ICCV)},
  year      = {2019},
  pages     = {9626--9635},
  doi       = {10.1109/ICCV.2019.00972},
  url       = {https://openaccess.thecvf.com/content_ICCV_2019/html/Tian_FCOS_Fully_Convolutional_One-Stage_Object_Detection_ICCV_2019_paper.html}
}

@article{li2023gfl,
  title   = {Generalized Focal Loss: Towards Efficient Representation Learning for Dense Object Detection},
  author  = {Li, Xiang and Lv, Chengqi and Wang, Wenhai and Li, Gang and Yang, Lingfeng and Yang, Jian},
  journal = {IEEE Transactions on Pattern Analysis and Machine Intelligence},
  year    = {2023},
  volume  = {45},
  number  = {3},
  pages   = {3139--3153},
  doi     = {10.1109/TPAMI.2022.3180392}
}

@inproceedings{li2021gflv2,
  title     = {Generalized Focal Loss V2: Learning Reliable Localization Quality Estimation for Dense Object Detection},
  author    = {Li, Xiang and Wang, Wenhai and Hu, Xiaolin and Li, Jun and Tang, Jinhui and Yang, Jian},
  booktitle = {Proceedings of the IEEE/CVF Conference on Computer Vision and Pattern Recognition (CVPR)},
  year      = {2021},
  pages     = {11627--11636},
  doi       = {10.1109/CVPR46437.2021.01146},
  url       = {https://openaccess.thecvf.com/content/CVPR2021/html/Li_Generalized_Focal_Loss_V2_Learning_Reliable_Localization_Quality_Estimation_for_CVPR_2021_paper.html}
}

@inproceedings{zheng2022ld,
  title     = {Localization Distillation for Dense Object Detection},
  author    = {Zheng, Zhaohui and Ye, Rongguang and Wang, Ping and Ren, Dongwei and Zuo, Wangmeng and Hou, Qibin and Cheng, Ming-Ming},
  booktitle = {Proceedings of the IEEE/CVF Conference on Computer Vision and Pattern Recognition (CVPR)},
  year      = {2022},
  pages     = {9397--9406},
  doi       = {10.1109/CVPR52688.2022.00919},
  url       = {https://openaccess.thecvf.com/content/CVPR2022/html/Zheng_Localization_Distillation_for_Dense_Object_Detection_CVPR_2022_paper.html}
}

@inproceedings{peng2025dfine,
  author = {Peng, Yansong and Li, Hebei and Wu, Peixi and Zhang, Yueyi and Sun, Xiaoyan and Wu, Feng},
  title = {{D-FINE}: Redefine Regression Task of {DETRs} as Fine-grained Distribution Refinement},
  booktitle = {International Conference on Learning Representations (ICLR)},
  url = {https://proceedings.iclr.cc/paper_files/paper/2025/hash/6cf58a87e3097e7d1f9be3e8693a93de-Abstract-Conference.html},
  year = {2025}
}

@inproceedings{sun2025ugs,
  title     = {Uncertainty-Aware Gradient Stabilization for Small Object Detection},
  author    = {Sun, Huixin and Li, Yanjing and Yang, Linlin and Cao, Xianbin and Zhang, Baochang},
  booktitle = {Proceedings of the IEEE/CVF International Conference on Computer Vision (ICCV)},
  year      = {2025},
  pages     = {8407--8417},
  doi       = {10.1109/ICCV51701.2025.00787},
  url       = {https://openaccess.thecvf.com/content/ICCV2025/html/Sun_Uncertainty-Aware_Gradient_Stabilization_for_Small_Object_Detection_ICCV_2025_paper.html}
}

@article{panter1951quantization,
  title   = {Quantization Distortion in Pulse-Count Modulation with Nonuniform Spacing of Levels},
  author  = {Panter, P. F. and Dite, W.},
  journal = {Proceedings of the IRE},
  year    = {1951},
  volume  = {39},
  number  = {1},
  pages   = {44--48},
  doi     = {10.1109/JRPROC.1951.230419}
}

@inproceedings{fu2018dorn,
  title     = {Deep Ordinal Regression Network for Monocular Depth Estimation},
  author    = {Fu, Huan and Gong, Mingming and Wang, Chaohui and Batmanghelich, Kayhan and Tao, Dacheng},
  booktitle = {Proceedings of the IEEE Conference on Computer Vision and Pattern Recognition (CVPR)},
  year      = {2018},
  pages     = {2002--2011},
  doi       = {10.1109/CVPR.2018.00214},
  url       = {https://openaccess.thecvf.com/content_cvpr_2018/html/Fu_Deep_Ordinal_Regression_CVPR_2018_paper.html}
}

@inproceedings{bhat2021adabins,
  title     = {{AdaBins}: Depth Estimation Using Adaptive Bins},
  author    = {Bhat, Shariq Farooq and Alhashim, Ibraheem and Wonka, Peter},
  booktitle = {Proceedings of the IEEE/CVF Conference on Computer Vision and Pattern Recognition (CVPR)},
  year      = {2021},
  pages     = {4008--4017},
  doi       = {10.1109/CVPR46437.2021.00400},
  url       = {https://openaccess.thecvf.com/content/CVPR2021/html/Bhat_AdaBins_Depth_Estimation_Using_Adaptive_Bins_CVPR_2021_paper.html},
  eprint    = {2011.14141}
}

@inproceedings{bhat2022localbins,
  title     = {{LocalBins}: Improving Depth Estimation by Learning Local Distributions},
  author    = {Bhat, Shariq Farooq and Alhashim, Ibraheem and Wonka, Peter},
  booktitle = {Computer Vision -- ECCV 2022},
  series    = {Lecture Notes in Computer Science},
  volume    = {13661},
  year      = {2022},
  pages     = {480--496},
  publisher = {Springer},
  doi       = {10.1007/978-3-031-19769-7_28}
}

@inproceedings{zhong2020anchorbox,
  title     = {Anchor Box Optimization for Object Detection},
  author    = {Zhong, Yuanyi and Wang, Jianfeng and Peng, Jian and Zhang, Lei},
  booktitle = {2020 IEEE Winter Conference on Applications of Computer Vision (WACV)},
  year      = {2020},
  pages     = {1275--1283},
  doi       = {10.1109/WACV45572.2020.9093498},
  url       = {https://arxiv.org/abs/1812.00469}
}

@inproceedings{feng2021tood,
  title     = {{TOOD}: Task-Aligned One-Stage Object Detection},
  author    = {Feng, Chengjian and Zhong, Yujie and Gao, Yu and Scott, Matthew R. and Huang, Weilin},
  booktitle = {Proceedings of the IEEE/CVF International Conference on Computer Vision (ICCV)},
  year      = {2021},
  pages     = {3490--3499},
  doi       = {10.1109/ICCV48922.2021.00349},
  url       = {https://openaccess.thecvf.com/content/ICCV2021/html/Feng_TOOD_Task-Aligned_One-Stage_Object_Detection_ICCV_2021_paper.html}
}

@misc{yao2021efficientdetr,
  title         = {Efficient {DETR}: Improving End-to-End Object Detector with Dense Prior},
  author        = {Yao, Zhuyu and Ai, Jiangbo and Li, Boxun and Zhang, Chi},
  year          = {2021},
  eprint        = {2104.01318},
  archiveprefix = {arXiv},
  primaryclass  = {cs.CV},
  doi           = {10.48550/arXiv.2104.01318},
  url           = {https://arxiv.org/abs/2104.01318},
  note          = {arXiv preprint}
}

@article{wang2022anchordetr,
  title   = {Anchor {DETR}: Query Design for Transformer-Based Detector},
  author  = {Wang, Yingming and Zhang, Xiangyu and Yang, Tong and Sun, Jian},
  journal = {Proceedings of the AAAI Conference on Artificial Intelligence},
  year    = {2022},
  volume  = {36},
  number  = {3},
  pages   = {2567--2575},
  doi     = {10.1609/aaai.v36i3.20158}
}

@misc{tang2019deeppcb,
  title         = {Online {PCB} Defect Detector On a New {PCB} Defect Dataset},
  author        = {Tang, Sanli and He, Fan and Huang, Xiaolin and Yang, Jie},
  year          = {2019},
  eprint        = {1902.06197},
  archiveprefix = {arXiv},
  primaryclass  = {cs.CV},
  doi           = {10.48550/arXiv.1902.06197},
  url           = {https://arxiv.org/abs/1902.06197},
  note          = {arXiv preprint}
}

@inproceedings{bergmann2019mvtec,
  title     = {{MVTec AD} -- A Comprehensive Real-World Dataset for Unsupervised Anomaly Detection},
  author    = {Bergmann, Paul and Fauser, Michael and Sattlegger, David and Steger, Carsten},
  booktitle = {Proceedings of the IEEE/CVF Conference on Computer Vision and Pattern Recognition (CVPR)},
  year      = {2019},
  pages     = {9584--9592},
  doi       = {10.1109/CVPR.2019.00982},
  url       = {https://openaccess.thecvf.com/content_CVPR_2019/html/Bergmann_MVTec_AD_--_A_Comprehensive_Real-World_Dataset_for_Unsupervised_Anomaly_CVPR_2019_paper.html}
}

@article{zhou2024csddnet,
  title   = {{CSDD-Net}: A Cross Semi-Supervised Dual-Feature Distillation Network for Industrial Defect Detection},
  author  = {Zhou, Mingle and Su, Zhanzhi and Li, Min and Wang, Yingjie and Li, Gang},
  journal = {Knowledge-Based Systems},
  year    = {2024},
  volume  = {306},
  eid   = {112751},
  doi     = {10.1016/j.knosys.2024.112751}
}

@article{su2024tcpnet,
  title   = {Revisiting the Application of Twin Connected Parallel Networks and Regression Loss Functions in Industrial Defect Detection},
  author  = {Su, Zhanzhi and Zhou, Mingle and Li, Min and Zhang, Zekai and Han, Delong and Li, Gang},
  journal = {Advanced Engineering Informatics},
  year    = {2024},
  volume  = {62},
  eid   = {102611},
  doi     = {10.1016/j.aei.2024.102611}
}

@misc{yolo26,
  author = {Jocher, Glenn and Qiu, Jing and Liu, Mengyu and Lyu, Shuai and Akyon, Fatih Cagatay and Kalfaoglu, Muhammet Esat},
  title = {{Ultralytics YOLO26}: Unified Real-Time End-to-End Vision Models},
  howpublished = {arXiv:2606.03748},
  year = {2026},
  doi = {10.48550/arXiv.2606.03748}
}

@software{yolo8,
  author = {Glenn Jocher and Ayush Chaurasia and Jing Qiu},
  title = {{Ultralytics YOLOv8}},
  version = {8.0.0},
  year = {2023},
  url = {https://github.com/ultralytics/ultralytics}
}

@software{yolo11,
  author = {Glenn Jocher and Jing Qiu},
  title = {{Ultralytics YOLO11}},
  version = {8.3.0},
  year = {2024},
  url = {https://github.com/ultralytics/ultralytics}
}

@inproceedings{yolo12,
  author = {Tian, Yunjie and Ye, Qixiang and Doermann, David},
  title = {{YOLOv12}: Attention-Centric Real-Time Object Detectors},
  booktitle = {Advances in Neural Information Processing Systems},
  volume = {38},
  pages = {87151--87175},
  year = {2025},
  doi = {10.52202/085713-2627}
}

@article{liu2025sfmw,
  author = {Liu, Lei and Du, Debao and Sun, Yeguo and Li, Yinyin},
  title = {{SFMW-YOLO}: A lightweight metal casting surface defect detection method based on modified {YOLOv8s}},
  journaltitle = {Expert Systems with Applications},
  year = {2025},
  volume = {287},
  eid = {128170},
  doi = {10.1016/j.eswa.2025.128170}
}

@book{tsybakov2009,
  author = {Tsybakov, Alexandre B.},
  title = {Introduction to Nonparametric Estimation},
  year = {2009},
  publisher = {Springer},
  doi = {10.1007/b13794}
}

@article{zheng2020ciou,
  author = {Zheng, Zhaohui and Wang, Ping and Liu, Wei and Li, Jinze and Ye, Rongguang and Ren, Dongwei},
  title = {{Distance-IoU} Loss: Faster and Better Learning for Bounding Box Regression},
  journal = {Proceedings of the AAAI Conference on Artificial Intelligence},
  volume = {34},
  number = {7},
  year = {2020},
  pages = {12993--13000},
  doi = {10.1609/aaai.v34i07.6999}
}

@article{xie2025refpn,
  title   = {An Efficient Re-parameterization Feature Pyramid Network on {YOLOv8} to the Detection of Steel Surface Defect},
  author  = {Xie, Weining and Ma, Weifeng and Sun, Xiaoyong},
  journal = {Neurocomputing},
  year    = {2025},
  volume  = {614},
  pages   = {128775},
  doi     = {10.1016/j.neucom.2024.128775}
}

@article{huang2022scale,
  title   = {Addressing Scale Imbalance for Small Object Detection with Dense Detector},
  author  = {Huang, Shuqin and Liu, Qiong},
  journal = {Neurocomputing},
  year    = {2022},
  volume  = {473},
  pages   = {68--78},
  doi     = {10.1016/j.neucom.2021.11.107}
}

@article{zhang2024dynamicla,
  title   = {A Dynamic Label Assignment Strategy for One-stage Detectors},
  author  = {Zhang, Yi and Luo, Chen},
  journal = {Neurocomputing},
  year    = {2024},
  volume  = {577},
  pages   = {127383},
  doi     = {10.1016/j.neucom.2024.127383}
}

@article{fu2023gaussianla,
  title   = {Gaussian Similarity-based Adaptive Dynamic Label Assignment for Tiny Object Detection},
  author  = {Fu, Ronghao and Chen, Chengcheng and Yan, Shuang and Heidari, Ali Asghar and Wang, Xianchang and Escorcia-Gutierrez, Jos{\'e} and Mansour, Romany F. and Chen, Huiling},
  journal = {Neurocomputing},
  year    = {2023},
  volume  = {543},
  pages   = {126285},
  doi     = {10.1016/j.neucom.2023.126285}
}

\end{document}